\documentclass{article} % For LaTeX2e
\usepackage{iclr2027_conference,times}
\iclrfinalcopy
\usepackage{amsmath,amsfonts,bm}

\def\eqref#1{equation~\ref{#1}}
\def\1{\bm{1}}

\DeclareMathAlphabet{\mathsfit}{\encodingdefault}{\sfdefault}{m}{sl}
\SetMathAlphabet{\mathsfit}{bold}{\encodingdefault}{\sfdefault}{bx}{n}

\usepackage{hyperref}
\usepackage{url}
\usepackage{xcolor}         % colors
\usepackage{graphicx}
\usepackage{caption}
\usepackage{subcaption}
\usepackage{wrapfig}
\usepackage{comment}
\usepackage{multirow}
\usepackage{booktabs}
\usepackage{amsmath}
\usepackage{amssymb}
\usepackage{float}

\title{Trajectory-aware Differentiable \\ Blur Augmentation for Image Deblurring}

\author{
Juhyun Bae\setcounter{footnote}{1}\thanks{These authors contributed equally to this work.}\quad
Sejin Park\footnotemark[2]\quad
Seung-Won Jung\setcounter{footnote}{0}\thanks{Corresponding author.} \\
Department of Electrical Engineering \\
Korea University \\
{\small\texttt{qowngus33@korea.ac.kr, sejin5485@korea.ac.kr, swjung83@korea.ac.kr}}
}

\begin{document}

\maketitle

\begin{abstract}

Image deblurring aims to recover sharp images degraded by motion blur caused by camera shake and object motion. Since collecting blur--sharp pairs covering diverse motion patterns is costly, blur augmentation provides an effective way to expand the training distribution, particularly under limited training data. However, existing methods primarily diversify blur patterns through random perturbations of blur magnitude and orientation, resulting in limited exploration of diverse motion trajectories underlying real-world blur formation. To overcome this limitation, we propose a differentiable trajectory-aware blur augmentation framework that explicitly expands motion-space coverage through trajectory modeling. Specifically, we introduce a Global Trajectory-aware Augmentation (GTA) module that parameterizes camera motion using motion dynamics and trajectory primitives to synthesize diverse motion trajectories. Furthermore, we propose a Local Trajectory-aware Augmentation (LTA) module to model spatially varying local motion, thereby capturing diverse local blur variations and enriching blur diversity. The differentiable formulation enables trajectory augmentation to be optimized through the deblurring objective. Experimental results demonstrate improved blur diversity and deblurring performance across both standard and limited-data training settings.
\end{abstract}

\section{Introduction}

Image deblurring aims to recover a latent sharp image from an observation degraded by camera or object motion during exposure~\citep{nah2017deep, tao2018scale}. The spatially varying nature of motion blur makes this an ill-posed restoration problem. Recent advances in computationally efficient architectures have benefited a wide range of computer vision tasks~\citep{wang2024rep, petersen2024convolutional, park2026overcoming}, including low-level vision~\citep{jo2021practical, park2025lut, lin2025eamamba}. In image deblurring, various network architectures have similarly been explored to improve both restoration performance and computational efficiency~\citep{zamir2022restormer, chen2022simple, kong2023efficient, kuo2025efficient, kong2025efficient}. Despite these advances, generalization to real-world blur remains challenging due to substantial variations in camera motion, object movement, and scene dynamics~\citep{rim2020real, rim2022realistic}. Such diversity is difficult to cover with a fixed set of blur--sharp training pairs.

%Blur augmentation improves deblurring generalization by expanding the diversity of motion patterns during training, particularly under limited training data~\citep{wu2024id, kim2025controllable}. Existing approaches synthesize additional blur through pixel-wise blur condition modeling~\citep{wu2024id} or geometry-aware motion synthesis~\citep{kim2025controllable}.
Blur augmentation provides an effective way to improve deblurring generalization by expanding the diversity of motion patterns encountered during training, particularly when training data are limited~\citep{wu2024id, kim2025controllable}. Existing approaches synthesize additional blur through pixel-wise blur condition modeling~\citep{wu2024id} or geometry-aware motion synthesis~\citep{kim2025controllable}.

Despite these advances, existing blur augmentation methods primarily perturb blur magnitude and orientation, providing only coarse control over trajectory geometry and temporal dynamics~\citep{wu2024id, kim2025controllable}. Moreover, augmentation pipelines are optimized separately from the deblurring network, preventing adaptation to motion patterns challenging for the current model. These limitations restrict motion diversity and the ability to explore diverse motion trajectories.

To address these limitations, we propose a differentiable trajectory-aware blur augmentation framework that directly augments motion trajectories while adapting to the deblurring objective. Specifically, we introduce a Global Trajectory-aware Augmentation (GTA) module that models camera motion through temporal dynamics and trajectory primitives, enabling diverse temporal and geometric variations. We further introduce a Local Trajectory-aware Augmentation (LTA) module that captures spatially varying residual motion, including motion from independently moving objects. The differentiable formulation enables trajectory perturbations to adapt to the deblurring objective, encouraging challenging and informative blur patterns during training.

Our contributions are as follows:
\begin{itemize}

\item We propose a differentiable trajectory-aware blur augmentation framework that enables trajectory perturbations to be optimized through the deblurring objective, synthesizing informative blur patterns beyond predefined random augmentations.

\item We introduce a Global Trajectory-aware Augmentation (GTA) module that parameterizes camera motion through temporal dynamics and trajectory primitives, enabling diverse trajectory generation beyond conventional magnitude- and orientation-based perturbations.

\item We introduce a Local Trajectory-aware Augmentation (LTA) module that models spatially varying residual motion, including motion induced by independently moving objects, complementing global camera motion with diverse local trajectories.

\item Extensive experiments across multiple deblurring architectures and datasets demonstrate consistent performance improvements, including under limited training-data settings.

\end{itemize}

\section{Related Work}
\subsection{Image Deblurring}

Image deblurring aims to recover a sharp image from a blurred observation degraded by camera shake or object motion. Early deep learning-based methods employed convolutional neural networks for blur kernel estimation and end-to-end restoration~\citep{nah2017deep, gong2017motion}, followed by recurrent, multi-scale, and multi-stage architectures that further improved deblurring performance~\citep{tao2018scale, zamir2021multi}. More recently, Transformer-based methods have further improved deblurring performance through advanced attention mechanisms and motion-aware feature modeling~\citep{chen2025polarization, kuo2025efficient}. Despite these advances, collecting blur--sharp pairs that sufficiently cover diverse real-world motion patterns remains costly and labor-intensive, resulting in limited blur diversity within practical training sets.

\subsection{Blur Augmentation}
Data augmentation has been widely used to improve model generalization by exposing networks to variations beyond the original training distribution~\citep{zhang2017mixup, cubuk2020randaugment}. Following this principle, recent blur augmentation methods synthesize additional motion blur patterns from blur--sharp pairs~\citep{wu2024id, kim2025controllable}. ID-Blau~\citep{wu2024id} represents blur using pixel-wise magnitude and orientation and generates controllable blurred images through diffusion-based reblurring, while GeoSyn~\citep{kim2025controllable} employs 3D-aware motion estimation to synthesize diverse blur by manipulating motion magnitude and direction.

Despite these advances, existing methods largely control blur through magnitude and orientation, providing only limited flexibility over the underlying motion trajectory. Moreover, blur augmentation is typically optimized independently of the deblurring objective, preventing it from adapting to motion patterns challenging for the current model. Existing approaches also have limited ability to model independently moving objects, restricting the diversity of spatially varying local blur.

\begin{figure*}[t]
    \centering
    \includegraphics[
        width=1.0\textwidth,
    ]{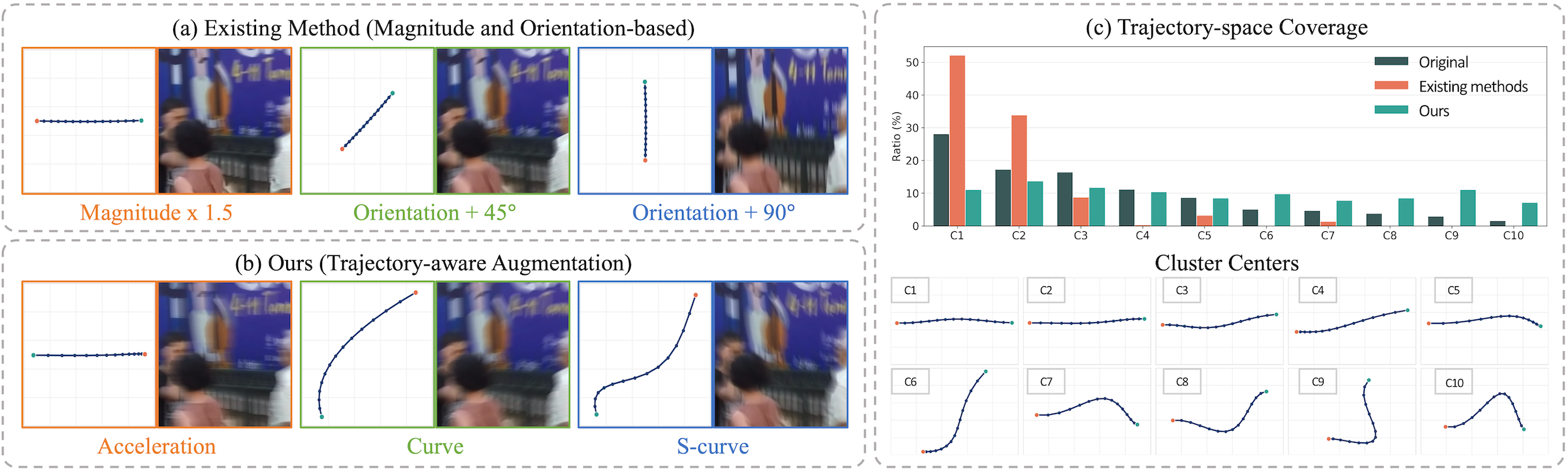}
    \caption{Motivation for trajectory-aware blur augmentation. (a) Existing magnitude/orientation methods yield limited trajectory variation. (b) Our method synthesizes diverse trajectories with temporal and geometric variations. 
    (c) Distribution of the original and augmented motion trajectories over clusters obtained from the GoPro training set, together with representative cluster centers. For all compared data, trajectories are estimated from the corresponding blur images using the same trajectory estimator and clustering protocol.}
    \label{fig:motivation}
    \vspace{-3pt}
\end{figure*}

\section{Method}
\subsection{Motivation}

Existing magnitude- and orientation-based blur augmentation methods~\citep{wu2024id, kim2025controllable} mainly alter coarse motion attributes and therefore produce only limited trajectory variations, as shown in Figure~\ref{fig:motivation}(a). To examine motion diversity in the original GoPro training set~\citep{nah2017deep}, we estimate a representative 2D motion trajectory for each training sample and cluster the trajectories by geometric shape after the normalization described in Appendix~\ref{app:trajectory_clustering}. As shown in Figure~\ref{fig:motivation}(c), the resulting clusters reveal substantial geometric variation in motion trajectories, which cannot be sufficiently represented by changes in magnitude and orientation alone.

These observations motivate augmenting trajectory geometry directly rather than relying solely on coarse motion attributes such as magnitude and orientation. Accordingly, we introduce Trajectory-aware Augmentation (TA), which explicitly perturbs the underlying motion trajectories and adapts these perturbations to the deblurring objective through a differentiable formulation.

\subsection{Overview}

Our framework comprises reblurring and deblurring stages. We first train a trajectory-aware reblurring network to reconstruct the observed blur from blur--sharp pairs, then use it to synthesize diverse blur augmentations for deblurring training.

\subsection{Global Trajectory-Aware Blur Augmentation}

\paragraph{Preliminaries}

Image-plane motion is represented using a backward-sampling convention over the normalized exposure interval $t\in[0,1]$. Translation is expressed in pixels and in-plane rotation in radians. Let $\mathbf v(t)\in\mathbb{R}^2$ denote the image-plane translational velocity at time $t$. The corresponding translational trajectory is defined by temporal integration:
\begin{equation}
\mathbf T(t)
=
\int_0^t \mathbf v(\xi)\,d\xi,
\qquad
\mathbf T(0)=\mathbf 0.
\label{eq:motion_trajectory}
\end{equation}
All motion quantities follow this backward-sampling convention and are initially defined relative to the exposure start, then re-centered at the sharp-image reference time $t_c=0.5$ for rendering.

\begin{figure*}[t]
    \centering
    \includegraphics[
        width=1.0 \textwidth
    ]{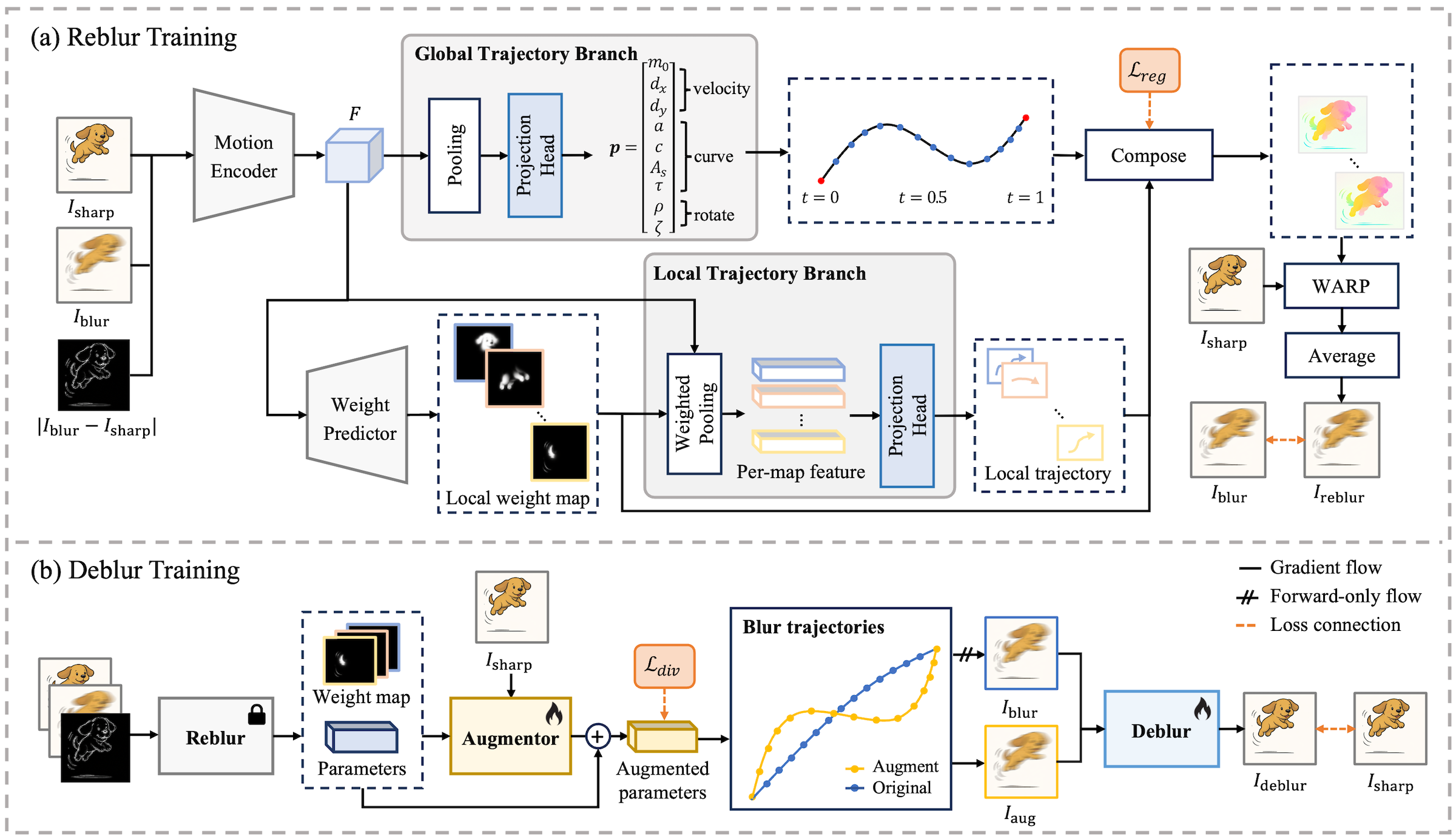}
    \caption{
(a) Overview of the proposed trajectory-aware reblurring framework. GTA reconstructs global camera motion through trajectory dynamics and geometry modeling, while LTA models spatially varying local residual motion.
(b) Deblurring training pipeline using the pretrained reblurring network to synthesize trajectory-aware augmented blur--sharp pairs for deblurring optimization.
}
    \label{fig:framework}
\end{figure*}

\paragraph{Motion Dynamics Modeling}
We model temporal motion dynamics using a linearly varying forward velocity:
\begin{equation}
v_{\mathrm{fwd}}(t)
=
m_0 + at,
\label{eq:forward_velocity}
\end{equation}
where $m_0$ denotes the initial forward velocity and $a$ denotes the constant forward acceleration.

\paragraph{Trajectory-aware Curve Modeling}

We parameterize motion with continuous velocity, acceleration, and trajectory primitives rather than independent displacement samples, producing coherent trajectories through temporal integration. Inspired by continuous-time trajectory estimation~\citep{Mueggler2015,Ovren2019}, we further model lateral motion relative to the initial motion direction. Specifically, the network predicts an unnormalized direction vector $(d_x,d_y)$, from which we define the initial direction $\mathbf d_0$ and its perpendicular direction $\mathbf n$:
\begin{equation}
\mathbf d_0
=
\begin{bmatrix}
d_{0,x}\\
d_{0,y}
\end{bmatrix}
=
\frac{1}{\sqrt{d_x^2+d_y^2+\epsilon}}
\begin{bmatrix}
d_x\\
d_y
\end{bmatrix},
\qquad
\mathbf n
=
\begin{bmatrix}
-d_{0,y}\\
d_{0,x}
\end{bmatrix},
\end{equation}
where $\epsilon>0$ is a small constant for numerical stability.

We model the lateral component using two trajectory primitives: a curve primitive with constant lateral acceleration $c$ and an S-curve primitive with acceleration amplitude $A_s$, transition time $\tau$, and a fixed transition-sharpness parameter $\eta$:
\begin{equation}
v_{\mathrm{curve}}(t)=ct,
\qquad
a_{\mathrm{scurve}}(t)
=
A_s\tanh\left(\eta(t-\tau)\right).
\end{equation}
Here, $\tau\in[0,1]$ specifies the time at which the S-curve lateral
acceleration crosses zero, while $\eta>0$ controls the sharpness of
the acceleration transition and is fixed throughout training.
\begin{equation}
v_{\mathrm{scurve}}(t)
=
\int_0^t a_{\mathrm{scurve}}(\xi)\,d\xi,
\qquad
v_{\mathrm{lat}}(t)
=
v_{\mathrm{curve}}(t)+v_{\mathrm{scurve}}(t).
\label{eq:trajectory_primitives}
\end{equation}

%The forward and lateral components are combined and integrated to obtain the camera trajectory:
The forward and lateral components are combined and integrated to obtain the predicted global translational trajectory
$\tilde{\mathbf T}(t)$:
\begin{equation}
\tilde{\mathbf v}(t)
=
v_{\mathrm{fwd}}(t)\mathbf d_0
+
v_{\mathrm{lat}}(t)\mathbf n,
\qquad
\tilde{\mathbf T}(t)
=
\int_0^t
\tilde{\mathbf v}(\xi)\,d\xi.
\label{eq:global_final}
\end{equation}

% This formulation produces camera trajectories with diverse temporal and geometric variations.

%Camera shake also involves in-plane rotation in addition to translational motion. 
\paragraph{Trajectory-aware Rotation Modeling}

In addition to translation, camera shake can involve in-plane rotation. We model the accumulated rotation angle over the exposure interval as
\begin{equation}
\phi(t)
=
\rho t
+
\frac{1}{2}\zeta t^2,
\end{equation}
where $\rho$ and $\zeta$ denote the initial angular velocity and constant angular acceleration, respectively.

\paragraph{Trajectory Parameter Prediction}
As shown in Figure~\ref{fig:framework}(a), the blurred and sharp images, together with their absolute difference, are encoded into motion-aware features:
\begin{equation}
\bm{F}
=
f_e\left(
\bm{I}_{\mathrm{blur}},
\bm{I}_{\mathrm{sharp}},
\left|\bm{I}_{\mathrm{blur}}-\bm{I}_{\mathrm{sharp}}\right|
\right).
\label{eq:latent}
\end{equation}
The feature map is globally averaged and fed to the global trajectory projection head $f_{p1}(\cdot)$:
\begin{equation}
\bm{z}=\operatorname{GAP}(\bm{F}),
\qquad
\bm{p}=f_{p1}(\bm{z}).
\end{equation}
The resulting global trajectory parameters are
\begin{equation}
\bm{p}
=
\left[
m_0,\,
d_x,\,
d_y,\,
a,\,
c,\,
A_s,\,
\tau,\,
\rho,\,
\zeta
\right]^\top .
\end{equation}

\subsection{Local Trajectory-Aware Blur Augmentation}

Real-world blur often exhibits spatially varying motion due to local scene dynamics, such as independently moving objects. To model these variations, we introduce LTA, which separates the spatial contribution of local motion components from their trajectory dynamics. From the latent feature $\mathbf F$ in Eq.~\ref{eq:latent}, LTA predicts $K$ spatial mixing weights:
\begin{equation}
w_k(\mathbf{x})
=
\frac{\exp(\hat w_k(\mathbf{x})/T_w)}
{\sum_{j=1}^{K}\exp(\hat w_j(\mathbf{x})/T_w)},
\end{equation}
where $\hat w_k(\mathbf x)$ is the unnormalized logit predicted from $\mathbf F$ for the $k$-th local motion component, $T_w=0.5$ is the softmax temperature used throughout training,
and $w_k(\mathbf x)$ represents the contribution of the component at location $\mathbf x$.

For each learned component $k=2,\ldots,K$, we use its spatially pooled
feature $\mathbf f_k$ and spatial moment $\boldsymbol{\mu}_k$ to predict
local trajectory parameters:
\begin{equation}
\mathbf f_k
=
\frac{\sum_{\mathbf{x}} w_k(\mathbf{x})\mathbf F(\mathbf{x})}
{\sum_{\mathbf{x}} w_k(\mathbf{x})},
\qquad
\mathbf q_k
=
f_{p2}\left([\mathbf f_k;\boldsymbol{\mu}_k]\right),
\end{equation}
where $\boldsymbol{\mu}_k$ encodes the spatial moments of $w_k(\mathbf x)$, and $f_{p2}$ is the local trajectory projection head. 

The predicted local trajectory parameter vector is
\begin{equation}
\mathbf q_k
=
\left[
m_{0,k},
d_{x,k},
d_{y,k},
a_k,
c_k,
A_{s,k},
\tau_k
\right]^\top.
\end{equation}

Each $\mathbf q_k$, for $k=2,\ldots,K$, defines a local translational
trajectory $\mathbf b_k(t)$ using the GTA parameterization without
rotation, while the first component is fixed as
$\mathbf b_1(t)\equiv\mathbf 0$. These trajectories are combined using
the predicted spatial mixing weights:
\begin{equation}
\Delta \mathbf T(t,\mathbf x)
=
\sum_{k=1}^{K}
w_k(\mathbf x)\mathbf b_k(t).
\label{eq:local_residual}
\end{equation}

The global trajectory captures scene-wide camera motion, whereas $\Delta\mathbf{T}(t,\mathbf{x})$ represents spatially varying local motion. The local components do not predict separate rotations; rotation is shared globally across the image.

We sample $N$ time points $\{t_j\}_{j=1}^{N}$ over $[0,1]$, using $t_c=0.5$ as the sharp-image reference time. The global translation, local trajectories, and global rotation are re-centered at $t_c$ and combined to construct the displacement fields $\mathbf{U}_j$. The sharp image is then warped at each sampled time and temporally averaged:
\begin{equation}
\bm I_{\mathrm{reblur}}
=
\frac{1}{N}
\sum_{j=1}^{N}
\mathcal W(\bm I_{\mathrm{sharp}},\mathbf U_j),
\label{eq:reblur_render}
\end{equation}
where $\mathcal W$ denotes the image warping operator. 

Further details on the reblurring network, reference centering, displacement-field construction, temporal sampling, and training procedure are provided in Appendix~\ref{app:reblurring_training}.

\subsection{Training Procedure}
\paragraph{Reblurring Network Training}
Using the predicted trajectories, the reblurring network reconstructs
the observed blur $\bm I_{\mathrm{blur}}$ from the sharp image
$\bm I_{\mathrm{sharp}}$ and is trained with the following loss:
\begin{equation}
\mathcal L_{\mathrm{reblur}}
=
\mathcal L_{\mathrm{rec}}
+
\mathcal L_{\mathrm{flow\text{-}reg}}
+
\mathcal L_{\mathrm{local\text{-}reg}}.
\end{equation}
Here, $\mathcal L_{\mathrm{rec}}$ is the reconstruction loss, while
$\mathcal L_{\mathrm{flow\text{-}reg}}$ and
$\mathcal L_{\mathrm{local\text{-}reg}}$ denote the weighted sums of the
displacement-field and local-motion regularization terms, respectively.
The local-motion regularization is omitted during global-motion pretraining.

\begin{figure*}[t]
    \centering
    \includegraphics[
        % width=0.93\textwidth,
        height=6.0cm,
    ]{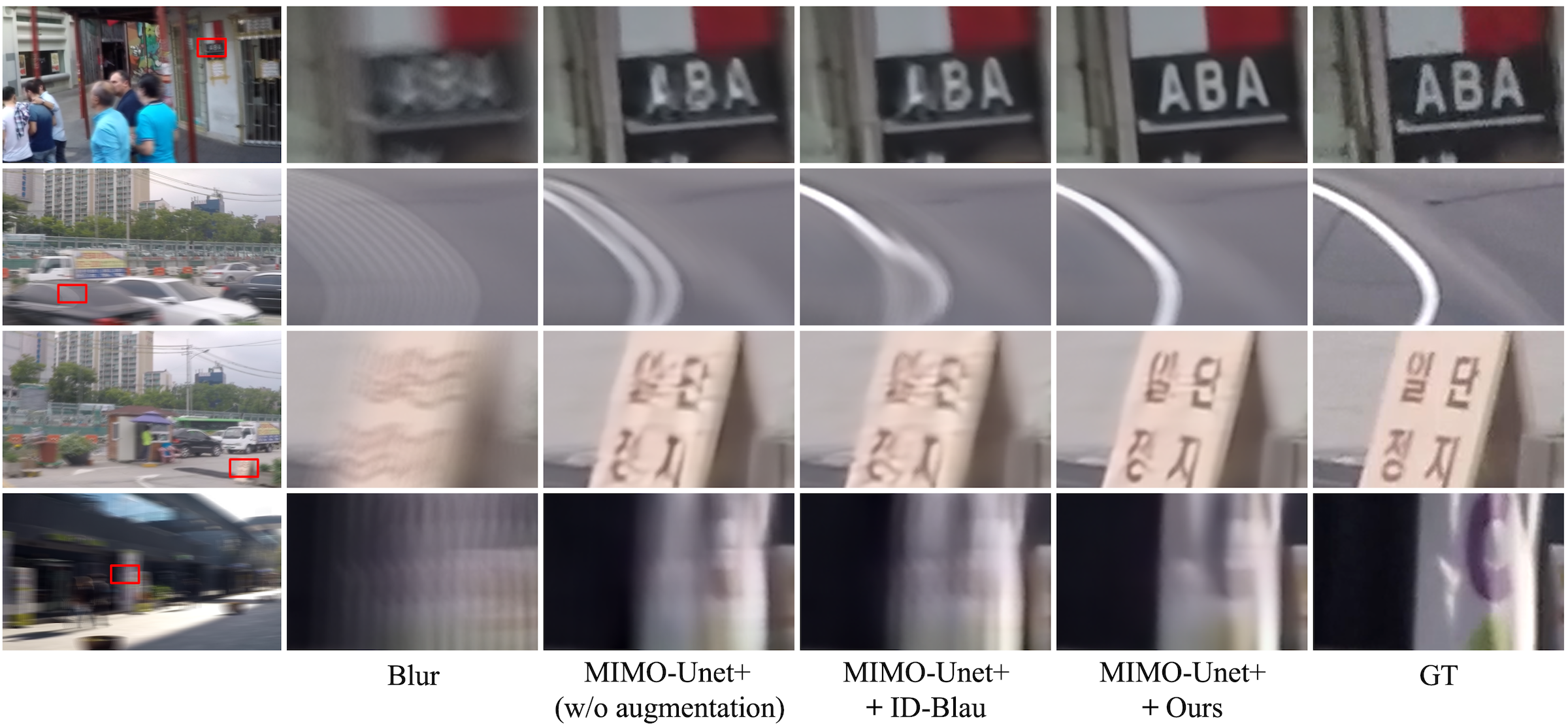}
    \caption{Qualitative comparison of deblurring results on representative benchmark images.}
    \label{fig:deblur_vis}
    \vspace{-5pt}
\end{figure*}

\paragraph{Deblurring Network Training}
 
%We introduce a learnable augmentation network (Augmentor) that perturbs trajectory parameters to generate challenging blur for the current deblurring model.

We introduce a learnable augmentation network (Augmentor) that perturbs trajectory parameters to synthesize challenging blur patterns for the deblurring model.

Given a blur--sharp pair, the pretrained reblurring network predicts $\bm p$, $\{\mathbf q_k\}_{k=2}^{K}$, and $\mathbf W=\{w_k(\mathbf x)\}_{k=1}^{K}$. Conditioned on these predictions and image-region features, Augmentor predicts normalized perturbations $\boldsymbol{\Delta}_g$ and $\{\boldsymbol{\Delta}_{l,k}\}_{k=2}^{K}$ through a shared motion encoder. These perturbations use the estimated sample-specific motion as an anchor while exploring controlled trajectory variations.

We scale the normalized perturbations by per-parameter standard deviations $\boldsymbol{\sigma}_g$ and $\boldsymbol{\sigma}_l$, estimated from the pretrained reblurring network's predictions on the training set and fixed thereafter:
\begin{equation}
\hat{\bm p}
=
\bm p
+
\alpha_g\boldsymbol{\sigma}_g
\odot\boldsymbol{\Delta}_g,
\qquad
\hat{\mathbf q}_k
=
\mathbf q_k
+
\alpha_l\boldsymbol{\sigma}_l
\odot\boldsymbol{\Delta}_{l,k},
\qquad
k=2,\ldots,K,
\end{equation}
where $\alpha_g$ and $\alpha_l$ control the global and local perturbation scales, respectively, and $\odot$ denotes element-wise multiplication. We keep $m_0$ and $m_{0,k}$ fixed and clip $\hat{\tau}$ and $\hat{\tau}_k$ to $[0,1]$.

%Further details are provided in Appendix~\ref{app:learn_traj_aug}.

Instead of perturbing pixels, Augmentor perturbs structured trajectory parameters. The normalized perturbations are bounded and scaled by empirical variation, enabling controlled motion deviations under the deblurring objective. We render the perturbed trajectories to obtain augmented blur:
\begin{equation}
\bm I_{\mathrm{aug}}
=
\mathcal B
\left(
\bm I_{\mathrm{sharp}};
\hat{\bm p},
\{\hat{\mathbf q}_k\}_{k=2}^{K},
\mathbf W
\right),
\end{equation}
where $\mathcal B(\cdot)$ denotes the differentiable blur renderer defined by the warping and temporal averaging process in Eq.~\ref{eq:reblur_render}. Let $\mathcal D(\cdot)$ denote the deblurring network and $\ell_{\mathrm{rec}}(\cdot,\cdot)$ its reconstruction loss.

We define the losses on the original and augmented blur as
\begin{equation}
\mathcal L_{\mathrm{orig}}
=
\ell_{\mathrm{rec}}
\left(
\mathcal D(\bm I_{\mathrm{blur}}),
\bm I_{\mathrm{sharp}}
\right),
\qquad
\mathcal L_{\mathrm{aug}}
=
\ell_{\mathrm{rec}}
\left(
\mathcal D(\bm I_{\mathrm{aug}}),
\bm I_{\mathrm{sharp}}
\right).
\end{equation}

The deblurring network is trained on both original and augmented samples:
\begin{equation}
\mathcal L_{\mathrm{deb}}
=
\frac{1}{2}
\left(
\mathcal L_{\mathrm{orig}}
+
\mathcal L_{\mathrm{aug}}
\right).
\end{equation}

Augmentor is optimized to generate challenging yet controlled and diverse trajectory perturbations:
\begin{equation}
\mathcal L_{\mathrm{augmentor}}
=
-\mathcal L_{\mathrm{aug}}
+
\lambda_{\mathrm{mag}}\mathcal L_{\mathrm{mag}}
-
\lambda_{\mathrm{div}}\mathcal L_{\mathrm{div}}.
\end{equation}
Here, $\mathcal L_{\mathrm{mag}}$ limits perturbation magnitude, while $\mathcal L_{\mathrm{div}}$ encourages variation in perturbation directions across the mini-batch. Augmentor and the deblurring network are optimized alternately; further details are provided in Appendix~\ref{app:learn_traj_aug}.

\begin{table*}[t]
\centering
\caption{Deblurring performance with varying amounts of GoPro training data.
Results are evaluated on the GoPro and HIDE test sets.
Best results are shown in \textbf{bold}.}
\label{tab:gopro_hide}

\setlength{\tabcolsep}{2.5pt}
\small

\begin{tabular}{ll l cccc cccc}
\toprule
\multirow{2}{*}{Backbone} &
\multirow{2}{*}{\raisebox{-0.6ex}{\shortstack{Data\\(\%)}}} &
\multirow{2}{*}{Aug.} &
\multicolumn{4}{c}{GoPro} &
\multicolumn{4}{c}{HIDE} \\
\cmidrule(lr){4-7}
\cmidrule(lr){8-11}

& & &
MUSIQ$^\uparrow$ & LPIPS$^\downarrow$ & PSNR$^\uparrow$ & DISTS$^\downarrow$ &
MUSIQ$^\uparrow$ & LPIPS$^\downarrow$ & PSNR$^\uparrow$ & DISTS$^\downarrow$ \\
\midrule

\multirow{9}{*}{\shortstack[l]{Concertormer\\ \citep{kuo2025efficient}}}

& \multirow{3}{*}{10\%}
& --        & 38.87          & 0.136          & 30.47          & 0.091
            & 45.70          & 0.160          & 28.82          & 0.094          \\
& & ID-Blau & 39.16          & 0.133          & 30.52          & 0.090
            & 47.17          & 0.158          & 28.77          & 0.092          \\
& & Ours    & \textbf{41.12} & \textbf{0.116} & \textbf{31.39} & \textbf{0.083}
            & \textbf{48.92} & \textbf{0.148} & \textbf{29.61} & \textbf{0.086} \\

\cmidrule(lr){2-11}

& \multirow{3}{*}{50\%}
& --        & 42.38          & 0.105          & 32.08          & 0.079
            & 50.71          & 0.126          & 30.40          & 0.078          \\
& & ID-Blau & 42.81          & 0.102          & 32.24          & 0.079
            & 49.92          & 0.128          & 30.42          & 0.081          \\
& & Ours    & \textbf{43.69} & \textbf{0.094} & \textbf{32.70} & \textbf{0.076}
            & \textbf{51.91} & \textbf{0.125} & \textbf{30.58} & \textbf{0.075} \\

\cmidrule(lr){2-11}

& \multirow{3}{*}{100\%}
& --        & 43.15          & 0.098          & 32.63          & 0.076
            & 51.72          & 0.118          & 30.80          & 0.074          \\
& & ID-Blau & 43.42          & 0.096          & 32.73          & 0.077
            & 51.59          & 0.118          & 30.77          & 0.078           \\
& & Ours    & \textbf{44.01} & \textbf{0.089} & \textbf{33.10} & \textbf{0.073}
            & \textbf{53.41} & \textbf{0.114} & \textbf{30.95} & \textbf{0.073} \\

\midrule

\multirow{9}{*}{\shortstack[l]{MIMO-UNet+\\ \citep{cho2021rethinking}}}

& \multirow{3}{*}{10\%}
& --        & 38.49          & 0.155          & 28.92          & 0.097
            & 43.64          & 0.192          & 26.71          & 0.113          \\
& & ID-Blau & 41.49          & 0.123          & 30.64          & 0.085
            & 48.37          & 0.157          & 28.50          & 0.090          \\
& & Ours    & \textbf{43.42} & \textbf{0.099} & \textbf{31.37} & \textbf{0.074}
            & \textbf{51.37} & \textbf{0.142} & \textbf{28.98} & \textbf{0.081} \\

\cmidrule(lr){2-11}

& \multirow{3}{*}{50\%}
& --        & 43.43          & 0.097          & 31.93          & 0.073
            & 51.79          & 0.132          & 29.50          & 0.076          \\
& & ID-Blau & 43.99          & 0.092          & 32.60          & 0.074
            & 52.19          & 0.124          & 30.35          & 0.076          \\
& & Ours    & \textbf{44.65} & \textbf{0.085} & \textbf{32.71} & \textbf{0.069}
            & \textbf{53.49} & \textbf{0.117} & \textbf{30.42} & \textbf{0.071} \\

\cmidrule(lr){2-11}

& \multirow{3}{*}{100\%}
& --        & 43.99          & 0.090          & 32.44          & 0.072
            & 52.13          & 0.124          & 30.00          & 0.073          \\
& & ID-Blau & 43.98          & 0.088          & 32.93          & 0.072
            & 52.48          & 0.117          & 30.68          & 0.073          \\
& & Ours    & \textbf{45.02} & \textbf{0.082} & \textbf{33.10} & \textbf{0.069}
            & \textbf{53.89} & \textbf{0.112} & \textbf{30.71} & \textbf{0.070} \\

\bottomrule
\end{tabular}

\vspace{-4mm}
\end{table*}

\section{Experiments}

\subsection{Experimental Setup}
We conduct experiments on GoPro~\citep{nah2017deep}, HIDE~\citep{shen2019human}, and RSBlur~\citep{rim2022realistic}. Following previous works~\citep{wu2024id,kim2025controllable}, models trained on GoPro are evaluated on both GoPro and HIDE. To study data efficiency, we construct 10\% and 50\% GoPro training subsets by sampling the corresponding proportion of blur--sharp pairs from each scene, with 100\% denoting the full training set. We evaluate deblurring performance using PSNR, LPIPS~\citep{zhang2018unreasonable}, DISTS~\citep{ding2020image}, and MUSIQ~\citep{ke2021musiq}. Model-specific architectures, optimization settings, and training schedules are provided in Appendix~\ref{app:training_details}.

\subsection{Performance Comparison}
\subsubsection{Quantitative Results}

\begin{wraptable}{r}{0.5\textwidth}
\vspace{-14mm}
\centering
\setlength{\tabcolsep}{3pt}
\caption{Comparison results on RSBlur.}
\vspace{-2mm}
\small
\label{tab:rsblur}
\begin{tabular}{lcc}
\toprule
Methods
& GMACs$^\downarrow$
& PSNR$^\uparrow$ \\
\midrule
Restormer~\citep{zamir2022restormer} & 141.00 & 33.69 \\
ConvIR-L~\citep{cui2024revitalizing} & 71.22 & 34.06 \\
NAFNet~\citep{chen2022simple} & 63.64 & 33.97 \\
\hspace{0.5em}+ ID-Blau~\citep{wu2024id} & 63.64 & 34.01 \\
\hspace{0.5em}+ GeoSyn~\citep{kim2025controllable} & 63.64 & 34.23 \\
\hspace{0.5em}+ Ours & 63.64 & \textbf{34.34} \\
\bottomrule
\end{tabular}
\vspace{-5mm}
\end{wraptable}
Table~\ref{tab:gopro_hide} evaluates the effectiveness of blur augmentation under varying amounts of training data. Our method consistently outperforms existing methods~\citep{wu2024id} across 10\%, 50\%, and 100\% of the GoPro training data, demonstrating its effectiveness in both data-scarce and full-data settings. Moreover, Table~\ref{tab:rsblur} shows that our method improves NAFNet on RSBlur without additional inference GMACs, outperforming ID-Blau under our protocol and the published GeoSyn result.

%We further evaluate our method on RSBlur in terms of performance and computational cost. As shown in Table~\ref{tab:rsblur}, our method improves the NAFNet baseline without increasing inference GMACs.  It also outperforms ID-Blau under our evaluation protocol and the published GeoSyn result, demonstrating its effectiveness on realistic blur.

\subsubsection{Qualitative Results}
Figure~\ref{fig:deblur_vis} presents qualitative comparisons using MIMO-UNet+ trained on the full GoPro training set. Our method better restores fine structures, text, and object boundaries across diverse scenes and blur patterns, consistent with the quantitative improvements. See Appendix~\ref{app:additional_qualitative}.
%Additional comparisons are provided in Appendix~\ref{app:additional_qualitative}.

\subsubsection{Trajectory-aware Blur Augmentations}

\begin{figure}[htbp]
    \centering
    \includegraphics[width=0.95\textwidth]{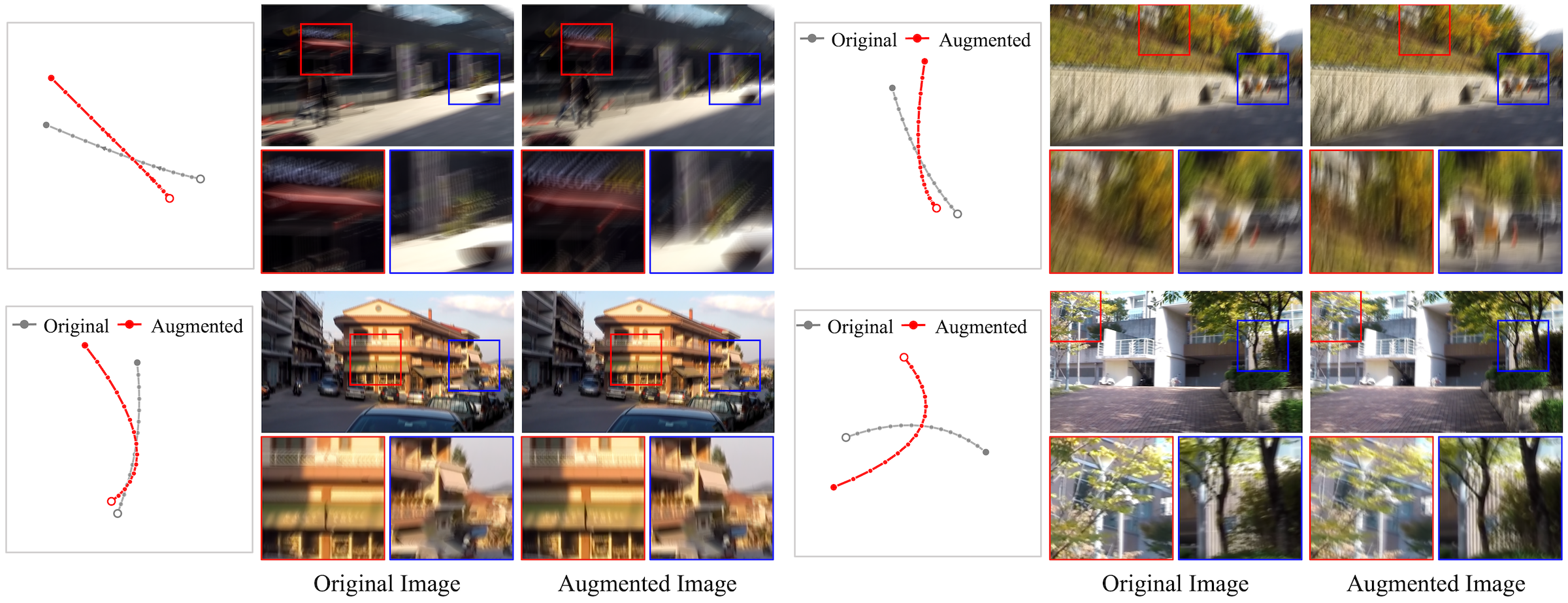}
    \caption{Visualization of trajectory-aware augmentation and the corresponding blur variations.}
    \label{fig:trajectory_aug}
    \vspace{-2mm}
\end{figure}

%Figure~\ref{fig:trajectory_aug} visualizes the augmented camera trajectories synthesized by our method and their corresponding blur augmentation results. The trajectory examples include acceleration, curve, and S-curve motions, illustrating diverse temporal and geometric variations from the original camera motion. The bottom examples show blur augmentations produced from the curve and S-curve trajectories, where the enlarged regions highlight the resulting changes in blur patterns. %Additional trajectory and blur augmentation examples are provided in the appendix.

\begin{figure}[htbp]
    \centering
    \vspace{-2mm}
    \includegraphics[width=0.93\textwidth]{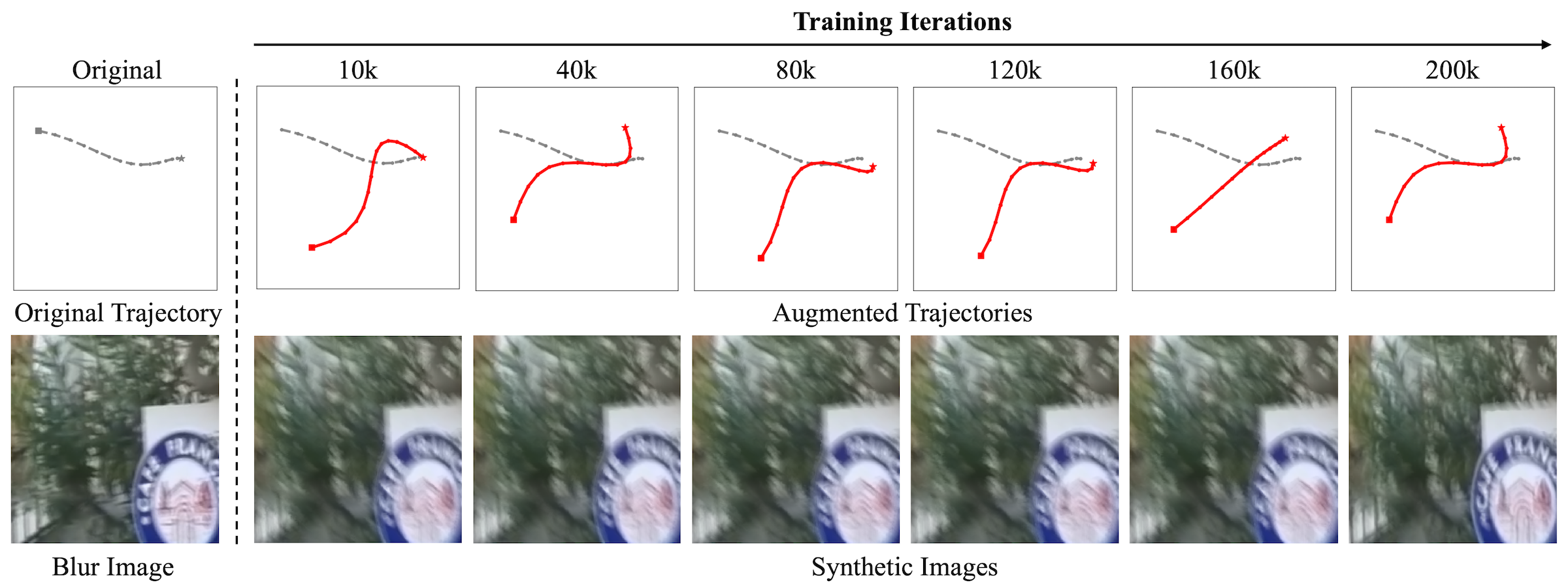}
    \caption{Evolution of learnable trajectory augmentation during deblurring training.}
    \label{fig:learnable_aug}
    \vspace{-3mm}
\end{figure}

Figure~\ref{fig:trajectory_aug} illustrates augmented camera trajectories with acceleration, curve, and S-curve motions, along with their corresponding blur variations. The enlarged regions highlight changes in blur patterns. Figure~\ref{fig:learnable_aug} further shows how these trajectories evolve during deblurring training, adapting to the deblurring objective to generate diverse and challenging blur patterns.

%Figure~\ref{fig:learnable_aug} shows how the augmented trajectory evolves during deblurring training. Since our augmentation is differentiable and optimized for the current deblurring objective, the trajectory adapts with the deblurring network, producing diverse and challenging blur patterns throughout training.

\subsubsection{Local Trajectory-aware Blur Augmentations}

\begin{figure}[htbp]
    \centering
    \vspace{-1mm}
    \includegraphics[width=0.9\textwidth]{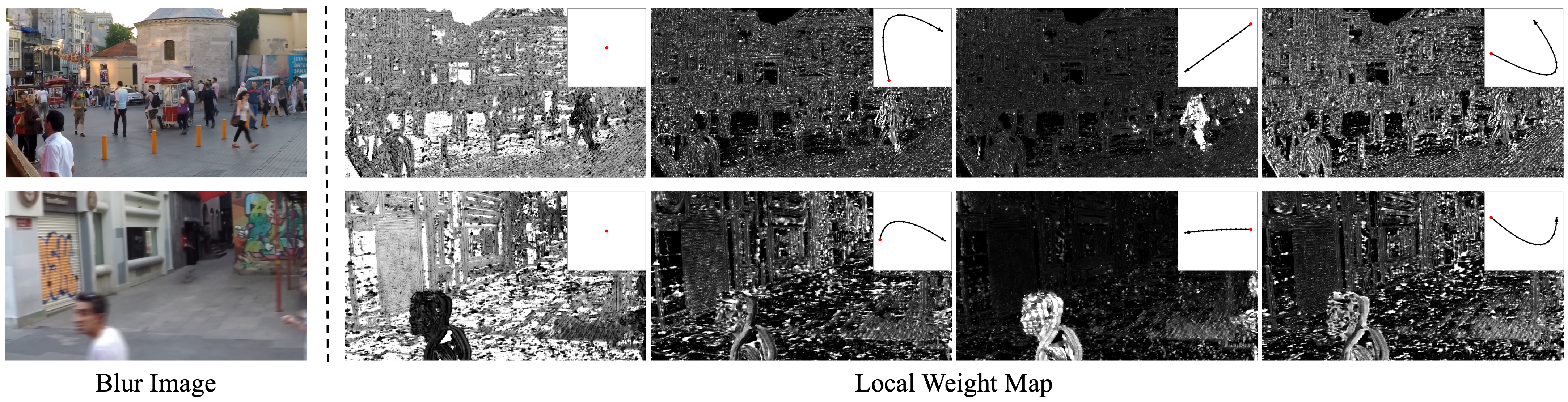}
    \vspace{-1mm}
    \caption{Visualization of local trajectory components and their spatial weights.}
    \label{fig:local_aug}
    \vspace{-3mm}
\end{figure}

Figure~\ref{fig:local_aug} visualizes the local trajectory components and spatial weights. 
We use $K=4$, with one zero-motion background and three learned motion components, enabling spatially varying blur augmentation. 
Additional results are provided in Appendix~\ref{app:additional_local_trajectory}.

\subsection{Ablation Study}

Table~\ref{tab:ablation} evaluates trajectory-aware modeling and differentiable augmentation using 10\% of the GoPro training data. Global and local trajectory modeling improves performance over the baseline, while differentiable augmentation outperforms random perturbations on GoPro and HIDE, demonstrating the benefit of feedback-driven optimization.

%Table~\ref{tab:ablation} evaluates trajectory-aware modeling and differentiable augmentation using 10\% of the GoPro training set. For a fair comparison, random and differentiable perturbations use the same augmentation ratio and training schedule, differing only in how trajectory perturbations are generated. Global and local trajectory modeling improves over the baseline, while differentiable augmentation consistently outperforms random perturbation on both GoPro and HIDE, demonstrating the benefit of adapting trajectory perturbations to the deblurring objective.

\begin{table}[htbp]
\centering

%\vspace{-2mm}
\caption{Ablation study of the proposed components on GoPro and HIDE.}
%\vspace{-2mm}
\label{tab:ablation}

\small
\setlength{\tabcolsep}{3.5pt}

\begin{tabular}{ccc|cccc|cccc}
\toprule
\multirow{2}{*}{GTA} &
\multirow{2}{*}{LTA} &
\multirow{2}{*}{Differentiable} &
\multicolumn{4}{c|}{GoPro} &
\multicolumn{4}{c}{HIDE} \\
& & &
MUSIQ$^\uparrow$ & LPIPS$^\downarrow$ & PSNR$^\uparrow$ & DISTS$^\downarrow$ &
MUSIQ$^\uparrow$ & LPIPS$^\downarrow$ & PSNR$^\uparrow$ & DISTS$^\downarrow$ \\
\midrule

& & &
38.49 & 0.155 & 28.92 & 0.097 &
43.64 & 0.192 & 26.71 & 0.113 \\

{\checkmark} & & &
{42.78} & {0.108} & {31.08} & {0.080} &
{49.94} & {0.155} & {28.63} & {0.088} \\

\checkmark & & \checkmark &
43.20 & 0.104 & 31.24 & 0.077 &
50.64 & 0.150 & 28.69 & 0.085 \\

\checkmark & \checkmark & &
42.39 & 0.106 & 31.19 & 0.077 &
50.76 & 0.147 & 28.78 & 0.083 \\

\checkmark & \checkmark & \checkmark &
\textbf{43.42} & \textbf{0.099} & \textbf{31.37} & \textbf{0.074} &
\textbf{51.37} & \textbf{0.142} & \textbf{28.98} & \textbf{0.081} \\

\bottomrule
\end{tabular}

\vspace{-3mm}
\end{table}

\subsection{Independent Trajectory Diversity Analysis}
\label{sec:independent_trajectory_diversity}

To assess trajectory diversity independently of our reblurring network, we employ a pretrained Motion-ETR model~\citep{zhang2021exposure} to estimate motion trajectories and compare their cluster distributions. Unlike the analysis in Figure~\ref{fig:motivation}(c), we retain uniformly sampled exposure-time points to account for temporal variations in motion.

\begin{figure}[htbp]
    \centering
    \includegraphics[width=0.97\linewidth]{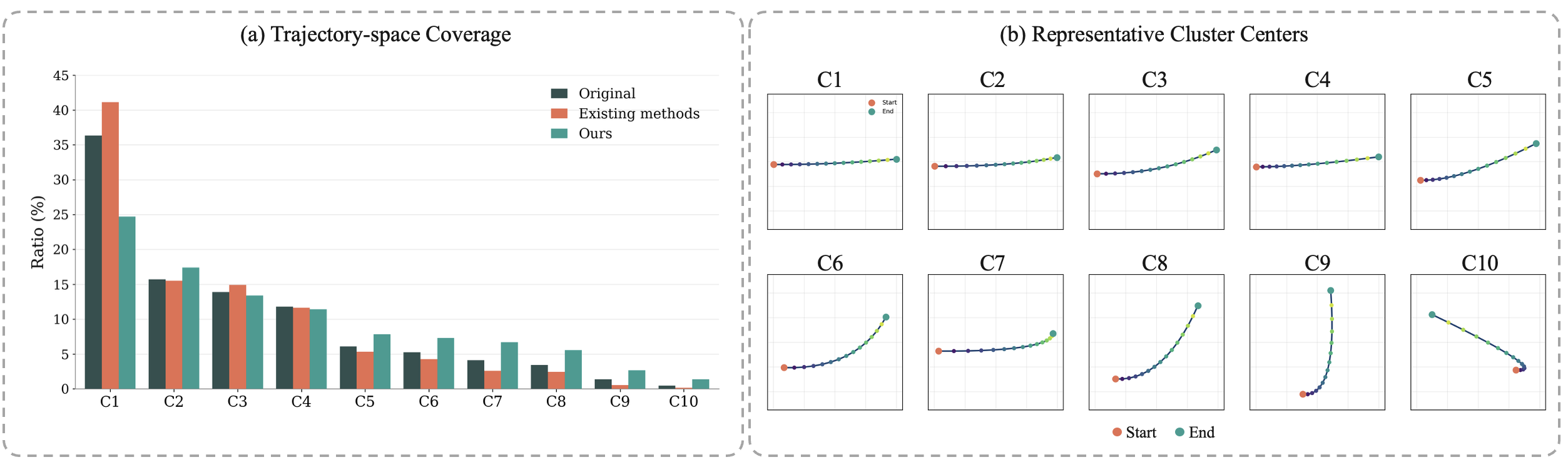}
    \caption{{Independent trajectory diversity analysis using Motion-ETR. (a) Trajectory cluster distributions of original GoPro data, existing methods, and ours. (b) Ten representative cluster centers, each visualized at 15 uniformly spaced exposure times.}} % (b) Ten representative cluster centers, each visualized with 15 uniformly spaced points along normalized trajectories.}}
    \label{fig:independent_trajectory_diversity}
\end{figure}

As shown in Figure~\ref{fig:independent_trajectory_diversity}, the analysis identifies diverse trajectory clusters in the original GoPro dataset, consistent with our findings in Figure~\ref{fig:motivation}(c). Existing augmentation methods remain concentrated in a limited number of clusters, whereas our method achieves broader coverage across different trajectory shapes. These results suggest that our augmentation produces more diverse motion patterns even when evaluated using an independent estimator that accounts for temporal motion during exposure. Further details are provided in Appendix~\ref{app:independent_trajectory_diversity}.

\subsection{Blur Diversity and Distributional Similarity}

\begin{wraptable}{r}{0.50\textwidth}
    \centering
    \vspace{-10pt}
    \captionsetup{font=small,skip=5pt}
    \caption{Blur diversity and distributional similarity with original GoPro blur on 2,075 matched sharp images.}
    \label{tab:blur_realism}
    \small
    \setlength{\tabcolsep}{2pt}
    \renewcommand{\arraystretch}{1.15}
    \color{black}
    \begin{tabular*}{\linewidth}{@{\extracolsep{\fill}}lcccc@{}}
        \toprule
        Method &
        FID$^{\downarrow}$ &
        CMMD$^{\downarrow}$ &
        Recall$^{\uparrow}$ &
        Coverage$^{\uparrow}$ \\
        \midrule
        ID-Blau
            & 26.49 & 0.094 & 0.944 & 0.978 \\
        Ours
            & \textbf{25.96} & \textbf{0.035}
            & \textbf{0.970} & \textbf{0.984} \\
        \bottomrule
    \end{tabular*}
    %\vspace{-10pt}
\end{wraptable}

We evaluate blur diversity using recall~\citep{kynkaanniemi2019improved} and coverage~\citep{naeem2020reliable}, along with FID~\citep{heusel2017gans} and CMMD~\citep{jayasumana2024rethinking} for distributional similarity. Using 2,075 matched GoPro images, we evaluate five variants generated following the original ID-Blau procedure and five checkpoints sampled at evenly spaced training epochs for our method, reporting averaged results.

As shown in Table~\ref{tab:blur_realism}, our method achieves higher recall and coverage than ID-Blau, while also obtaining lower FID and CMMD against the original GoPro blur distribution. These results suggest that our method generates diverse blur patterns without deviating substantially from the original blur distribution, although physical realism cannot be directly verified. Further evaluation details are provided in Appendix~\ref{app:blur_distribution}.

\begin{table}[t]
\centering
\small
\setlength{\tabcolsep}{2pt}
\captionsetup{position=top,skip=4pt,
justification=raggedright,singlelinecheck=false}

% Left: Cross-domain Generalization
\begin{minipage}[t]{0.41\linewidth}
\centering
\caption{Generalization from GoPro to real-world blur datasets.}
\label{tab:cross_domain}
\renewcommand{\arraystretch}{1.05}

\begin{tabular*}{\linewidth}{@{\extracolsep{\fill}\hspace{2pt}}llcc}
\toprule
\rule[-5pt]{0pt}{16.6pt}
Test Set & Aug. & PSNR$^{\uparrow}$ & LPIPS$^{\downarrow}$ \\
\midrule
\multirow{3}{*}{RSBlur}
& --      & 27.36 & 0.334 \\
& ID-Blau & 26.34 & 0.386 \\
& Ours    & \textbf{27.84} & \textbf{0.310} \\
\midrule
\multirow{3}{*}{RealBlur-J}
& --      & 26.54 & 0.174 \\
& ID-Blau & 26.35 & 0.190 \\
& Ours    & \textbf{26.55} & \textbf{0.165} \\
\midrule
\multirow{3}{*}{RealBlur-R}
& --      & 33.65 & 0.097 \\
& ID-Blau & 33.76 & 0.095 \\
& Ours    & \textbf{33.77} & \textbf{0.080} \\
\bottomrule
\end{tabular*}
\end{minipage}\hfill%
% Right: Mamba-based Evaluation
\begin{minipage}[t]{0.56\linewidth}
\centering
\caption{Deblurring results on GoPro and HIDE using the Mamba-based EVSSM model.}
\label{tab:mamba}
\renewcommand{\arraystretch}{1.66}

\begin{tabular*}{\linewidth}{@{\extracolsep{\fill}\hspace{2pt}}llcccc}
\toprule
Dataset & Aug. &
MUSIQ$^{\uparrow}$ &
PSNR$^{\uparrow}$ &
LPIPS$^{\downarrow}$ &
DISTS$^{\downarrow}$ \\
\midrule
\multirow{3}{*}{GoPro}
& --      & 37.89 & 30.06 & 0.143 & 0.092 \\
& ID-Blau & 42.30 & 31.35 & 0.113 & 0.083 \\
& Ours    & \textbf{42.98} & \textbf{31.82}
          & \textbf{0.102} & \textbf{0.077} \\
\midrule
\multirow{3}{*}{HIDE}
& --      & 45.03 & 28.46 & 0.166 & 0.098 \\
& ID-Blau & 50.12 & 29.55 & 0.137 & 0.084 \\
& Ours    & \textbf{51.41} & \textbf{30.04}
          & \textbf{0.128} & \textbf{0.078} \\
\bottomrule
\end{tabular*}
\end{minipage}
\end{table}
\vspace{-5pt}

\subsection{Generalization}
\paragraph{{Cross-domain Generalization}}

To evaluate cross-domain generalization, we train Concertormer on GoPro and evaluate it on three real-world blur datasets, RSBlur, RealBlur-J, and RealBlur-R~\citep{rim2020real,rim2022realistic}. As shown in Table~\ref{tab:cross_domain}, our method consistently achieves higher PSNR and lower LPIPS than both the baseline and ID-Blau across all three datasets, demonstrating improved generalization from synthetic to real-world blur.

%\vspace{-5pt}

\paragraph{{Cross-architecture Generalization}}
To evaluate architectural generality, we extend our experiments to EVSSM~\citep{kong2025efficient}, a Mamba-based deblurring network. We train EVSSM using the same 10\% GoPro training subset as the other backbones. Table~\ref{tab:mamba} shows that our method outperforms the baseline and ID-Blau across all metrics on GoPro and HIDE, further supporting its applicability to different architectures. Details are provided in Appendix~\ref{app:training_details}.

\section{Conclusion}
We proposed a differentiable trajectory-aware blur augmentation framework that expands motion diversity through global camera trajectory modeling and spatially varying local motion modeling. By explicitly representing temporal dynamics and trajectory geometry, our method generates diverse blur patterns beyond conventional magnitude- and orientation-based perturbations. Its differentiable formulation further enables trajectory augmentation to adapt to the deblurring objective. Experiments across multiple datasets, architectures, and training-data settings demonstrate improved deblurring performance and generalization. \paragraph{Limitations}
Our framework does not explicitly model depth-dependent occlusion or camera-specific degradations, such as saturation, sensor noise, and rolling-shutter effects. Furthermore, the deblurring objective may provide less informative feedback during early training.

\subsubsection*{Acknowledgments}
% {This work was supported by the National Research Foundation of Korea (NRF) grant funded by the Korea government (MSIT) (No. RS-2026-25608457).}
{This work was supported by the National Research Foundation of Korea (NRF) grant funded by the Korea government (MSIT) (No. RS-2026-25608457) and by the Basic Science Research Program through the National Research Foundation of Korea (NRF) funded by the Ministry of Education (No. RS-2026-25567561).}

\subsection*{AI use statement}
In this work, we used generative AI tools to obtain feedback on our research methodology and experimental evaluation. Additionally, we used generative AI tools for grammar checking and minor language editing of the manuscript. We critically reviewed all AI-generated feedback and manually verified the resulting edits to ensure that they preserved the intended meaning and technical accuracy of the manuscript. We take responsibility for the final content of this work, including text, claims, or artifacts produced with the aid of generative AI.

\subsection*{Ethics statement}
This work does not involve human subjects, sensitive personal data, or other ethical issues requiring special consideration. We are not aware of any specific concerns related to privacy, fairness, harmful applications, conflicts of interest, or research integrity under the ICLR Code of Ethics.

\subsection*{Reproducibility statement}
We provide detailed implementation and training settings in the appendix, including model architecture, training schedule, optimization parameters, and other experimental details required to reproduce our results. Additional details on the datasets, evaluation settings, and experimental protocols are also provided in the appendix.

%Use unnumbered third level headings for the acknowledgments. All
%acknowledgments, including those to funding agencies, go at the end of the paper.

\bibliography{iclr2027_conference}
\bibliographystyle{iclr2027_conference}

\appendix

\section{Training and Experimental Details}
\label{app:training_details}
\subsection{Experimental Scope}
\label{app:experimental_scope}

Our experiments are designed to evaluate whether the proposed trajectory-aware blur augmentation improves deblurring under limited training data and across different network architectures.
We therefore consider 10\%, 50\%, and 100\% of the GoPro training set and evaluate both convolution-based and Transformer-based deblurring models, including MIMO-UNet+~\citep{cho2021rethinking} and the recent Concertormer~\citep{kuo2025efficient}.
This allows us to examine both data efficiency and architectural generality of the proposed augmentation.

\subsection{Comparison with Existing Blur Augmentation}
\label{app:augmentation_comparison}

\paragraph{Comparison Protocol}

%For a fair comparison, all reproducible competing methods are trained using the same baseline training pipeline and evaluated across the same network architectures and experimental settings. 
For a fair comparison, all reproducible competing augmentation methods are trained using the same baseline training pipeline and evaluated across the same network architectures and experimental settings. GeoSyn~\citep{kim2025controllable} is the only exception, since its official code and pretrained blur-synthesis model are not publicly available. Similar to ID-Blau~\citep{wu2024id}, GeoSyn primarily diversifies blur by manipulating motion magnitude and direction. Without access to its code or pretrained model, we are unable to retrain GeoSyn under different backbones and experimental settings or conduct further quantitative and qualitative comparisons. 
Therefore, we report the performance on RSBlur published in the original GeoSyn paper in Table~\ref{tab:rsblur}. Using the reported GeoSyn result as a reference, our method achieves higher deblurring performance on RSBlur. Except for GeoSyn, all reproducible augmentation methods are trained and evaluated under the same experimental setup. The Restormer and ConvIR-L results in Table~\ref{tab:rsblur} are taken from \citet{kim2025controllable}.

%Except for GeoSyn, all reproducible augmentation methods and deblurring backbones are trained and evaluated under the same experimental setup.

\paragraph{Dataset Subsets.}
For the limited-data experiments, we construct scene-balanced GoPro~\citep{nah2017deep} subsets by independently sampling the specified proportion of blur--sharp image pairs from each training scene. All crops originating from the same image are kept together. We use a fixed random seed of 0, and the resulting image lists are shared across all compared methods to ensure identical training subsets.

For each of the 10\%, 50\%, and 100\% data regimes, we train our trajectory-aware reblurring network and the deblurring network using the corresponding GoPro training subset.
We also retrain the ID-Blau reblurring model using the same subset for each data regime.
Thus, both augmentation methods use reblurring models trained on the same GoPro training images available in the corresponding deblurring experiment.

\paragraph{Evaluation Metrics.}
We evaluate full-resolution RGB outputs using PSNR, LPIPS~\citep{zhang2018unreasonable}, DISTS~\citep{ding2020image}, and MUSIQ~\citep{ke2021musiq}. All metrics are computed using the \texttt{pyiqa} implementation. No border cropping or Y-channel conversion is applied. PSNR, LPIPS, and DISTS are computed between the restored image and its ground-truth sharp image, whereas MUSIQ is computed on the restored image.
For RSBlur, we use the official training and test splits and follow the evaluation protocol established by the original RSBlur benchmark~\citep{rim2022realistic}.

\subsection{Reblurring Network Training}
\label{app:reblurring_training}
% Reblurring network training settings, epochs/iterations, optimizer, learning rate, batch size, and main hyperparameters, loss function
\paragraph{Network Architecture.}
The reblurring network uses a lightweight NAFNet~\citep{chen2022simple} as its backbone.
It takes the concatenation of the blur image, sharp image, and their absolute difference as a 9-channel input.
We use a channel width of 8, encoder block configuration $[1,1,1,28]$, one middle block, and decoder block configuration $[1,1,1,1]$.
The backbone produces a 128-channel motion feature map $\mathbf F$, from which a $K$-channel output head predicts the spatial mixing logits.

The global projection head $f_{p1}$ consists of global average pooling followed by a two-layer MLP with dimensions $128\rightarrow128\rightarrow9$.
The local projection head $f_{p2}$ takes the concatenation of the component-wise pooled feature and its five-dimensional spatial moment vector, and uses a three-layer MLP with dimensions $133\rightarrow128\rightarrow128\rightarrow7$.
ReLU activations are applied between successive linear layers.

\paragraph{Spatial Moments.}
Unless stated otherwise, all numerical-stability constants denoted by
$\epsilon$ in the main paper and appendix are set to $10^{-8}$.
The spatial mixing weights $\{w_k\}_{k=1}^{K}$ are obtained using softmax
normalization with a fixed temperature $T_w=0.5$.

The first local component represents the background, with its trajectory fixed at zero:
\begin{equation}
\mathbf b_1(t)\equiv\mathbf 0,
\qquad t\in[0,1].
\end{equation}
The remaining components $k=2,\ldots,K$ model spatially varying residual motion. Pixels with large $w_1(\mathbf x)$ primarily follow global camera motion, with little local displacement.

For each learned component $k=2,\ldots,K$, we summarize the spatial distribution of its weight map using five moments. 
Let $\mathbf r=(r_x,r_y)^\top$ denote coordinates normalized to $[-1,1]$.
The total weight and weighted spatial center of component $k$ are
\begin{equation}
Z_k
=
\sum_{\mathbf r} w_k(\mathbf r)+\epsilon,
\qquad
\bar{\mathbf r}_k
=
\frac{1}{Z_k}
\sum_{\mathbf r}
w_k(\mathbf r)\mathbf r.
\end{equation}
The corresponding weighted covariance matrix is
\begin{equation}
\mathbf C_k
=
\frac{1}{Z_k}
\sum_{\mathbf r}
w_k(\mathbf r)
(\mathbf r-\bar{\mathbf r}_k)
(\mathbf r-\bar{\mathbf r}_k)^\top.
\end{equation}
Here, $\epsilon=10^{-8}$ suppresses unstable spatial moments when a component has negligible total weight.
The spatial moment vector is
\begin{equation}
\boldsymbol{\mu}_k
=
[
\bar r_{k,x},
\bar r_{k,y},
C_{k,xx},
C_{k,yy},
C_{k,xy}
]^\top,
\end{equation}
which encodes the spatial center, spread, and covariance of the $k$-th
weight map.

\paragraph{Temporal Sampling.}
We uniformly sample $N$ time points including both endpoints of the
normalized exposure interval:
\begin{equation}
t_j
=
\frac{j-1}{N-1},
\qquad
j=1,\ldots,N.
\end{equation}
Throughout the paper, we use the exposure center $t_c=0.5$ as the
sharp-image reference time. With $N=15$, the reference time coincides
with the central temporal sample, i.e., $t_c=t_8$.

The global translation, local trajectories, and global rotation are
initially defined relative to the start of exposure. We convert them
into reference-centered quantities as
\begin{equation}
\tilde{\mathbf T}_c(t)
=
\tilde{\mathbf T}(t)-\tilde{\mathbf T}(t_c),
\qquad
\mathbf b_{k,c}(t)
=
\mathbf b_k(t)-\mathbf b_k(t_c),
\qquad
\phi_c(t)
=
\phi(t)-\phi(t_c).
\end{equation}
The reference-centered local displacement residual is
\begin{equation}
\Delta\mathbf T_c(t,\mathbf x)
=
\sum_{k=1}^{K}
w_k(\mathbf x)\mathbf b_{k,c}(t),
\qquad
\mathbf b_{1,c}(t)\equiv\mathbf 0.
\end{equation}
Thus, the first component contributes no additional local displacement,
while the remaining components describe spatially varying residual
motion relative to the global camera trajectory.

\paragraph{Displacement-Field Construction.}
At each sampled time $t_j$, we construct the displacement field by
combining the reference-centered global rotation, global translation,
and local motion residual:
\begin{equation}
\mathbf U_j(\mathbf x)
=
\bigl(
\mathbf R(\phi_c(t_j))-\mathbf I_2
\bigr)
(\mathbf x-\mathbf o)
+
\tilde{\mathbf T}_c(t_j)
+
\Delta\mathbf T_c(t_j,\mathbf x).
\end{equation}
Here, $\mathbf x$ and $\mathbf U_j(\mathbf x)$ denote the pixel
coordinate and pixel displacement, respectively, in the rendered
image, and
\begin{equation}
\mathbf o
=
\left(
\frac{W_{\mathrm{img}}-1}{2},
\frac{H_{\mathrm{img}}-1}{2}
\right)^\top
\end{equation}
is the image center, where $W_{\mathrm{img}}$ and $H_{\mathrm{img}}$
denote the image width and height, respectively. The matrix
$\mathbf I_2$ is the $2\times2$ identity matrix.
The rotation matrix is
\begin{equation}
\mathbf R(\phi)
=
\begin{bmatrix}
\cos\phi & -\sin\phi\\
\sin\phi & \cos\phi
\end{bmatrix}.
\end{equation}

Rotation and translation are modeled as additive image-plane
displacement components rather than as a composed SE(2) camera pose.
Under the backward-sampling convention,
$\mathbf x+\mathbf U_j(\mathbf x)$ specifies the location sampled from
the reference sharp image for output pixel $\mathbf x$ at time $t_j$.
We evaluate the sharp image at this location using bilinear
interpolation, with border replication for coordinates outside the
image.

\paragraph{Training settings.}
We train separate reblurring networks on the GoPro~\citep{nah2017deep} and RSBlur~\citep{rim2022realistic} training splits for their respective experiments. During training, we randomly crop aligned $256\times256$ patches from each image pair and apply horizontal flips and rotations for data augmentation. We use a batch size of 32 and a fixed random seed of 0 for reproducibility.

The motion network uses $N=15$ temporal samples and $K=4$ local components. The first local component is the fixed zero-motion background component, and the three components are learned local-motion components. The softmax temperature for the spatial mixing weights is fixed to $T_w=0.5$. The transition-sharpness parameter is fixed to $\eta=6$ for both global and learned local S-curve primitives throughout training. The transition times $\tau$ and $\{\tau_k\}_{k=2}^{K}$ are constrained to $[0,1]$.

% \paragraph{Two-stage optimization.}
% Training is performed in two stages. We first train the global-motion model for 80 epochs,
% then continue training for 920 epochs with local motion
% enabled, retaining the weights learned during global-motion
% pretraining. We use AdamW with $\beta_1 = \beta_2 = 0.9$ and a weight decay of $10^{-3}$ throughout training. The initial learning rate is set to $10^{-3}$ for global-motion pretraining and $5 \times 10^{-4}$ for joint training. A separate optimizer and learning-rate scheduler are initialized for each stage, and the scheduler is updated after every optimization step.

\paragraph{Two-stage optimization.}
For GoPro, training is performed in two stages.
We first train the reblurring network for 80 epochs with the local-motion branch disabled.
We then enable the local-motion branch and jointly train the global- and local-motion components for an additional 920 epochs, retaining the weights learned during the first stage.
We use AdamW with $\beta_1=\beta_2=0.9$ and a weight decay of $10^{-3}$ throughout training.
During the first stage, the learning rate is cosine-annealed from $1\times10^{-3}$ to $1\times10^{-7}$ over 80 epochs.
For joint training, we initialize a new optimizer and cosine-annealing scheduler and decay the learning rate from $5\times10^{-4}$ to $1\times10^{-7}$ over 920 epochs.
The scheduler is updated after every optimization step without learning-rate warm-up.
For each stage, the cosine-annealing period is set to the total number of optimization steps in that stage.
For RSBlur, we train a separate reblurring network using the same training settings, except that the total training duration is reduced to 300 epochs: 80 epochs of global-motion pretraining followed by 220 epochs of joint training.

\paragraph{Training Objective.}
Let $\mathbf U_j$ denote the displacement field at temporal sample $j$,
and let
\begin{equation}
\mathbf U_j^{\mathrm{loc}}
=
\Delta\mathbf T_c(t_j,\cdot)
\end{equation}
denote the local displacement residual. Let $w_k(\mathbf r)$ denote
the spatial mixing weight of component $k$. We use
$\operatorname{mean}(\cdot)$ to average over all dimensions of its
argument, including the batch dimension.

The reconstruction loss is
\begin{equation}
\mathcal L_{\mathrm{rec}}
=
\operatorname{mean}
\left(
\left|
\bm I_{\mathrm{reblur}}
-
\bm I_{\mathrm{blur}}
\right|
\right).
\end{equation}

We regularize the spatial and temporal variations of the complete
displacement fields:
\begin{align}
\mathcal L_{\mathrm{flow\text{-}TV}}
&=
\frac{1}{N}
\sum_{j=1}^{N}
\left[
\operatorname{mean}
\left(
|D_x\mathbf U_j|
\right)
+
\operatorname{mean}
\left(
|D_y\mathbf U_j|
\right)
\right],
\\
\mathcal L_{\mathrm{flow\text{-}2nd}}
&=
\frac{1}{N-2}
\sum_{j=2}^{N-1}
\operatorname{mean}
\left(
\left|
\mathbf U_{j+1}
-
2\mathbf U_j
+
\mathbf U_{j-1}
\right|
\right).
\end{align}
Here, $D_x$ and $D_y$ are spatial forward-difference operators.
Regularization acts on the full displacement field $\mathbf U_j$, including both global rotation and local residual motion.

For local motion, we penalize the residual magnitude and mixing-weight
entropy:
\begin{align}
\mathcal L_{\mathrm{local\text{-}mag}}
&=
\frac{1}{N}
\sum_{j=1}^{N}
\operatorname{mean}
\left(
|\mathbf U_j^{\mathrm{loc}}|
\right),
\\
\mathcal L_{\mathrm{weight\text{-}ent}}
&=
-
\operatorname{mean}_{b,\mathbf r}
\left[
\sum_{k=1}^{K}
w_k^{(b)}(\mathbf r)
\log
\left(
\max
\left(
w_k^{(b)}(\mathbf r),
10^{-8}
\right)
\right)
\right],
\end{align}
where $b$ indexes samples in the batch and $\mathbf r$ indexes spatial
locations in the weight map. The local-magnitude term limits the
strength of local displacement, while the entropy term encourages
concentrated component assignments.

The two regularization terms in the main-text training objective are
defined as
\begin{align}
\mathcal L_{\mathrm{flow\text{-}reg}}
&=
10^{-3}
\mathcal L_{\mathrm{flow\text{-}TV}}
+
10^{-4}
\mathcal L_{\mathrm{flow\text{-}2nd}},
\\
\mathcal L_{\mathrm{local\text{-}reg}}
&=
10^{-3}
\mathcal L_{\mathrm{local\text{-}mag}}
+
10^{-5}
\mathcal L_{\mathrm{weight\text{-}ent}}.
\end{align}

The fixed zero-motion component provides a background anchor. Pixels
assigned a large value of $w_1(\mathbf x)$ follow the global camera
motion without an additional local displacement. Together with
$\mathcal L_{\mathrm{local\text{-}mag}}$, this encourages the learned
local components to represent spatially varying residual motion rather
than scene-wide motion.

We use the full objective during joint training. During global-motion
pretraining, local motion is disabled and
$\mathcal L_{\mathrm{local\text{-}reg}}$ is omitted.

\subsection{Learnable Trajectory Augmentation}
\label{app:learn_traj_aug}

\paragraph{Augmentor Architecture.}
The pretrained reblurring network predicts global parameters $\mathbf p\in\mathbb R^9$, local parameters $\{\mathbf q_k\}_{k=2}^{K}$ with $\mathbf q_k\in\mathbb R^7$, and spatial mixing weights $\{w_k\}_{k=1}^{K}$, while the first local component is fixed as $\mathbf b_1(t)\equiv\mathbf 0$. Augmentor encodes the sharp image using three $3\times3$ convolutional layers with channel dimensions $3\rightarrow32\rightarrow64\rightarrow128$, each with stride 2 and ReLU. Global and component-specific image features are obtained by global spatial pooling and spatial-weight-guided pooling, respectively. Each spatial weight map is additionally encoded using three $3\times3$ convolutional layers with channel dimensions $1\rightarrow32\rightarrow64\rightarrow64$ and strides $4$, $4$, and $2$, followed by global average pooling. 
The global and local inputs are first mapped to a common 128-dimensional feature space using separate linear projections followed by ReLU activations.
These features are then processed by a shared motion encoder consisting of two 128-dimensional linear layers with ReLU activations.
Separate global and local output heads, each consisting of a linear layer followed by $\tanh$, predict 9-dimensional global and 7-dimensional local perturbations in $[-1,1]$, respectively.
No perturbation is predicted for the fixed zero-motion component.

\paragraph{Parameter-wise Trajectory Perturbation.}
Because trajectory parameters have different numerical ranges, we normalize their perturbation scales using empirical statistics from the pretrained reblurring network. 
Before deblurring training, we estimate the per-parameter standard deviations separately for each data regime using its corresponding training subset and keep them fixed thereafter. 
For local trajectories, the statistics are computed across both images and the learned local-motion components $k=2,\ldots,K$.

Let $\boldsymbol{\sigma}_g$ and $\boldsymbol{\sigma}_l$ denote the
standard deviations of the global and local trajectory parameters,
respectively. The perturbed parameters are
\begin{equation}
\hat{\mathbf p}
=
\mathbf p
+
\alpha_g
\boldsymbol{\sigma}_g
\odot
\boldsymbol{\Delta}_g,
\qquad
\hat{\mathbf q}_k
=
\mathbf q_k
+
\alpha_l
\boldsymbol{\sigma}_l
\odot
\boldsymbol{\Delta}_{l,k},
\quad
k=2,\ldots,K,
\end{equation}
where $\alpha_g=1.0$ and $\alpha_l=0.3$ control the global and local
perturbation scales, respectively, and $\odot$ denotes element-wise
multiplication.

The initial forward velocities $m_0$ and $\{m_{0,k}\}_{k=2}^{K}$ remain unchanged, while the remaining trajectory
parameters are adaptively perturbed. 
% This preserves the sample-specific base motion scale while allowing Augmentor to modify trajectory dynamics and geometry.
Accordingly, the entries of $\boldsymbol{\Delta}_g$ and $\boldsymbol{\Delta}_{l,k}$ corresponding to $m_0$ and $m_{0,k}$ are set to zero. 
The spatial mixing weights are preserved so that augmentation modifies local trajectory dynamics while retaining the estimated spatial motion regions. 
The perturbed transition times $\hat{\tau}$ and $\{\hat{\tau}_k\}_{k=2}^{K}$ are hard-clipped to $[0,1]$, with zero gradients outside this interval.
The first local trajectory remains fixed as $\mathbf b_1(t)\equiv\mathbf 0$.

For the random perturbation baseline in Table~\ref{tab:ablation}, normalized perturbations are independently sampled from $\mathcal U(-1,1)$ and scaled by $\alpha_g\boldsymbol{\sigma}_g$ and $\alpha_l\boldsymbol{\sigma}_l$ for the global and learned local trajectory parameters, respectively. 
The first zero-motion component remains fixed.

During augmentation, we retain $N=15$, $K=4$, and $\eta=6$,
along with the spatial mixing weights $\mathbf W=\{w_k(\mathbf x)\}_{k=1}^{K}$ predicted using $T_w=0.5$.
We pass the perturbed trajectory parameters through the differentiable
blur renderer to synthesize an augmented blurry image:
\begin{equation}
\bm I_{\mathrm{aug}}
=
\mathcal B
\left(
\bm I_{\mathrm{sharp}};
\hat{\mathbf p},
\{\hat{\mathbf q}_k\}_{k=2}^{K},
\mathbf W
\right).
\end{equation}

\paragraph{Augmentation Objective.}
Augmentor is optimized to generate trajectory perturbations that are challenging for the current deblurring network while controlling their magnitude and encouraging diversity:
\begin{equation}
\mathcal L_{\mathrm{augmentor}}
=
-\mathcal L_{\mathrm{aug}}
+
\lambda_{\mathrm{mag}}
\mathcal L_{\mathrm{mag}}
-
\lambda_{\mathrm{div}}
\mathcal L_{\mathrm{div}},
\end{equation}
where $\mathcal L_{\mathrm{aug}}$ is the deblurring reconstruction loss on augmented samples. 
We use $\lambda_{\mathrm{mag}}=10^{-4}$ and $\lambda_{\mathrm{div}}=1.0$.

We stack the learned local-motion perturbations as
$\boldsymbol{\Delta}_l
=\operatorname{stack}_{k=2}^{K}\boldsymbol{\Delta}_{l,k}$,
excluding the fixed zero-motion component, which has no learnable trajectory perturbation. 
The magnitude regularization penalizes the element-wise squared magnitude of the normalized global and local perturbations:
\begin{equation}
\mathcal L_{\mathrm{mag}}
=
\operatorname{mean}
\left(
\boldsymbol{\Delta}_g
\odot
\boldsymbol{\Delta}_g
\right)
+
\operatorname{mean}
\left(
\boldsymbol{\Delta}_l
\odot
\boldsymbol{\Delta}_l
\right),
\end{equation}
where $\operatorname{mean}(\cdot)$ averages over all dimensions of its argument, including the batch dimension.
The zero entries corresponding to $m_0$ and $m_{0,k}$ are retained in both the mean computations and the subsequent vectorization.

For each sample $b$, we concatenate its global and learned local perturbations into a vector and normalize it:
\begin{equation}
\mathbf d_b
=
\left[
\boldsymbol{\Delta}^{(b)}_g;
\operatorname{vec}
\left(
\boldsymbol{\Delta}^{(b)}_l
\right)
\right],
\qquad
\mathbf u_b
=
\frac{\mathbf d_b}
{\max(\|\mathbf d_b\|_2,\epsilon)},
\end{equation}
where $\operatorname{vec}$ flattens the learned local perturbations and $\epsilon=10^{-8}$ ensures numerical stability.
For perturbation vectors with $\|\mathbf d_b\|_2\geq\epsilon$, normalization makes the diversity term depend on direction rather than magnitude.
We then define the diversity objective as
\begin{equation}
\mathcal L_{\mathrm{div}}
=
\frac{1}{B}
\sum_{b=1}^{B}
\|
\mathbf u_b-\bar{\mathbf u}
\|_2^2,
\qquad
\bar{\mathbf u}
=
\frac{1}{B}
\sum_{b=1}^{B}
\mathbf u_b,
\end{equation}
where $B>1$ is the batch size.
Because $\mathcal L_{\mathrm{div}}$ is subtracted from the Augmentor objective, minimizing $\mathcal L_{\mathrm{augmentor}}$ promotes dispersion of normalized parameter perturbations across samples.
When all $\mathbf u_b$ have unit norm, this term equals $1-\|\bar{\mathbf u}\|_2^2$; it therefore favors a small batch-mean vector but does not by itself guarantee broad trajectory-space coverage.
All Augmentor training configurations use a batch size greater than one.

\paragraph{Alternating Optimization.}
We first train the deblurring network for 5,000 iterations without updating Augmentor, providing a sufficiently informative deblurring objective before learnable augmentation begins. After this warm-up, Augmentor is updated once every four deblurring iterations.

Augmentor is optimized using AdamW with an initial learning rate of $5\times10^{-4}$, which is decayed to $1\times10^{-6}$ using a cosine annealing scheduler.

During an Augmentor update, the deblurring network's parameters are frozen, but gradients propagate through the network and differentiable blur renderer to Augmentor. The augmented images are then resynthesized using the updated trajectory perturbations and detached from the augmentation graph before the deblurring update.

We train the deblurring network on original and augmented samples with equal weighting:
\begin{equation}
\mathcal L_{\mathrm{deb}}
=
\frac{1}{2}
\left(
\mathcal L_{\mathrm{orig}}
+
\mathcal L_{\mathrm{aug}}
\right).
\end{equation}
The pretrained reblurring network remains frozen throughout the entire deblurring stage. 
The first local component remains fixed as the zero-motion background component, and all synthesized image intensities are clamped to $[0,1]$.

\subsection{Deblurring Network Training}
% details
\paragraph{Training Settings.}
We follow the augmentation procedure in Appendix~\ref{app:learn_traj_aug}, keeping each backbone's architecture, optimizer settings, and data augmentation identical across methods.
Across GoPro subsets, Concertormer~\citep{kuo2025efficient} scales training iterations with subset size, while MIMO-UNet+~\citep{cho2021rethinking} uses a fixed epoch count, maintaining approximately equal epochs across data regimes for each backbone.
NAFNet~\citep{chen2022simple} is used only for full-data RSBlur.
Reported batch sizes count original blur--sharp pairs; augmentation concatenates their augmented counterparts with equal loss weights, doubling the effective batch size.

\paragraph{MIMO-UNet+ Training}
We train MIMO-UNet+~\citep{cho2021rethinking} using the original architecture.
The network is trained for 3,000 epochs using $256\times256$ randomly cropped patches with a batch size of 4.
We use the Adam optimizer with an initial learning rate of $1\times10^{-4}$ and a cosine annealing scheduler.
Following the original implementation, the training objective consists of multi-scale spatial and frequency-domain reconstruction losses.
Random horizontal flipping is applied for data augmentation.

\paragraph{Concertormer Training}
For Concertormer~\citep{kuo2025efficient}, we use a lightweight variant with the channel width reduced to 24 and the block depths set to $[2,2,7,2,7,2,2]$, while retaining the original block design.
The model is trained for 30K, 150K, and 300K iterations in the 10\%, 50\%, and 100\% data regimes, respectively, using randomly cropped $256\times256$ patches with a batch size of 8.
These schedules maintain approximately the same number of effective epochs across the three data regimes.
We retain the original training objective without modification.
We use AdamW with an initial learning rate of $1\times10^{-3}$, which is decayed to $1\times10^{-7}$ using a cosine annealing scheduler.

\paragraph{NAFNet Training}
We use NAFNet~\citep{chen2022simple} with a channel width of 64 and the encoder--decoder configuration of $[1,1,1,28]$ encoder blocks, one middle block, and $[1,1,1,1]$ decoder blocks.
The network is trained for 550K iterations using $256\times256$ randomly cropped patches with a batch size of 16.
We retain the original training objective without modification.
We use AdamW with $\beta_1=\beta_2=0.9$.
The initial learning rate is set to $1\times10^{-3}$ and decayed to $1\times10^{-7}$ using a cosine annealing scheduler.
Random flipping and rotation are applied for data augmentation.

{
\paragraph{EVSSM Training}
We use EVSSM~\citep{kong2025efficient} with a feature dimension of 48, block configuration $[6,6,12]$, expansion factor of 3, and no bias.
The network is trained for 20K iterations using 10\% of the GoPro training set, sharing the same sampled subset as other backbones.
We use AdamW with an initial learning rate of $1\times10^{-3}$, weight decay of $10^{-3}$, and $\beta_1=\beta_2=0.9$. The learning rate is decayed to $1\times10^{-7}$ using a cosine annealing scheduler, with gradient clipping at 0.01.
Following the original implementation, the training objective combines an L1 reconstruction loss and a frequency-domain L1 loss weighted by 0.1.
}

\section{Additional Analysis}
\subsection{Reblurring Reconstruction Analysis}
\label{app:reblur_analysis}

\begin{table}[H]
\centering
% \caption{Reblurring performance with varying numbers of local trajectory components.}
\caption{Reblurring performance for different numbers of local trajectory components $K$ on the GoPro dataset. All models are trained on the full GoPro training set and evaluated on the official GoPro test split. $K$ includes one fixed zero-motion component.}
\label{tab:reblur_k}
\small
\setlength{\tabcolsep}{5pt}
\begin{tabular}{c|ccc}
\toprule
Local Components & PSNR$\uparrow$ & LPIPS$\downarrow$ & DISTS$\downarrow$ \\
\midrule
GTA only (no LTA) & 34.17 & 0.082 & 0.059 \\
$K=2$             & 38.87 & 0.034 & 0.031 \\
$K=4$             & 41.55 & 0.024 & 0.023 \\
$K=8$             & 41.73 & 0.023 & 0.022 \\
\bottomrule
\end{tabular}
\end{table}
Table~\ref{tab:reblur_k} evaluates the effect of the number of local trajectory components on reblurring reconstruction. For this experiment, each reblurring network is trained using the full GoPro training set~\citep{nah2017deep} and evaluated on the official GoPro test split. Adding local trajectory components substantially improves reconstruction performance over GTA alone, indicating the importance of modeling spatially varying residual motion. Performance continues to improve as $K$ increases, but $K=4$ captures most of the reconstruction gain, with only marginal additional improvement at $K=8$.

%Performance continues to improve as $K$ increases, but the gain becomes marginal beyond $K=4$, supporting our use of $K=4$ as a practical balance between reconstruction accuracy and model complexity.

%Performance continues to improve as $K$ increases, but the gain becomes marginal beyond $K=4$. We therefore use $K=4$ in all subsequent experiments to balance reconstruction accuracy and model complexity. 
\subsection{Trajectory Primitive Ablation}
\label{app:primitive_ablation}

% The basic motion setting perturbs motion direction, temporal acceleration, and global rotation, while curve and S-curve perturbations are enabled as indicated in the table.
\begin{table}[H]
\centering
% \caption{Ablation of trajectory primitives under the 10\% GoPro training setting.}
\caption{Ablation of trajectory primitives under the 10\% GoPro training setting. ``Motion'' denotes perturbations of motion direction, temporal acceleration, and global rotation.}
\label{tab:primitive_ablation}
\setlength{\tabcolsep}{3.5pt}
\small
\begin{tabular}{ccc cccc cccc}
\toprule
\multirow{2}{*}{Motion} &
\multirow{2}{*}{Curve} &
\multirow{2}{*}{S-curve} &
\multicolumn{4}{c}{GoPro} &
\multicolumn{4}{c}{HIDE} \\
\cmidrule(lr){4-7}
\cmidrule(lr){8-11}
& & &
MUSIQ$\uparrow$ & LPIPS$\downarrow$ & PSNR$\uparrow$ & DISTS$\downarrow$ &
MUSIQ$\uparrow$ & LPIPS$\downarrow$ & PSNR$\uparrow$ & DISTS$\downarrow$ \\
\midrule
            &            &            &
38.49 & 0.155 & 28.92 & 0.097 &
43.64 & 0.192 & 26.71 & 0.113 \\
\checkmark  &            &            & 43.04 & 0.106 & 30.94 & 0.076 & 49.71 & 0.153 & 28.58 & 0.084 \\
\checkmark  & \checkmark &            & 43.34 & 0.102 & 31.26 & 0.077 & 51.21 & 0.158 & 28.54 & 0.085 \\
\checkmark  &            & \checkmark & 42.89 & 0.104 & 31.19 & 0.078 & 50.76 & 0.153 & 28.72 & 0.086 \\
\checkmark  & \checkmark & \checkmark &
\textbf{43.42} & \textbf{0.099} & \textbf{31.37} & \textbf{0.074} &
\textbf{51.37} & \textbf{0.142} & \textbf{28.98} & \textbf{0.081} \\
\bottomrule
\end{tabular}
\end{table}
Table~\ref{tab:primitive_ablation} evaluates the contribution of individual trajectory primitives under the 10\% GoPro training setting. All variants use the same training subset and optimization settings and are evaluated on the GoPro and HIDE test sets. Here, Motion denotes perturbations of motion direction, temporal acceleration, and global rotation, while Curve and S-curve additionally perturb the corresponding trajectory primitives. Basic motion perturbation provides a substantial gain over the baseline, while curve and S-curve modeling introduce complementary geometric trajectory variations. Combining all trajectory primitives achieves the best performance across all metrics on both datasets.

\subsection{Trajectory Clustering}
\label{app:trajectory_clustering}
To analyze trajectory-shape diversity in Figure~\ref{fig:motivation}(c), we compare the original GoPro blur, the publicly released ID-Blau dataset~\citep{wu2024id}, and our augmented blur. ID-Blau represents existing methods that primarily manipulate motion magnitude and orientation, while GeoSyn's blur-synthesis model is not publicly available. For all groups, our pretrained reblurring network estimates global trajectories from blur--sharp pairs.

To isolate trajectory geometry from magnitude and orientation, we translate each trajectory to the origin, normalize its path length, and resample it at uniform arc-length intervals. We align the initial direction horizontally and vertically reflect trajectories with negative endpoint $y$-coordinates.

The normalized coordinates are flattened and standardized before $K$-means clustering ($K=10$). Standardization statistics and cluster centers are fitted on the original GoPro trajectories, while augmented trajectories are assigned to their nearest centers using the same preprocessing.

The resulting distributions measure trajectory-shape coverage rather than temporal dynamics, as arc-length resampling removes temporal spacing. They reflect model-estimated trajectories rather than ground-truth motion.

{

\subsection{Independent Trajectory Diversity Analysis}
\label{app:independent_trajectory_diversity}

We use the frozen, pretrained quadratic Motion-ETR model~\citep{zhang2021exposure} as an independent trajectory estimator, replacing our GTA/LTA motion estimator. For each blurred image, we extract the center-pixel exposure trajectory at 15 uniformly spaced exposure-time samples and smooth its coordinates using a Savitzky--Golay filter (window length 11, polynomial order 3).

We follow the normalization and clustering protocol in Appendix~\ref{app:trajectory_clustering}, except that we retain uniformly sampled exposure-time points without arc-length resampling to preserve temporal information. We use five variants generated following the original ID-Blau procedure and five checkpoints sampled at evenly spaced training epochs for ours, generating one blurred image per checkpoint to ensure equal augmentation counts.

}

{

\subsection{Blur Distribution Evaluation Protocol}
\label{app:blur_distribution}

We evaluate blur distribution similarity using 2,075 matched GoPro images. For each image, we randomly select a fixed $256\times256$ crop and apply the same spatial coordinates to the reference blur and all compared methods, ensuring consistent image content across distributions.

% We evaluate both methods against the original GoPro blur on 2,075 matched sharp images, using five author-provided variants for ID-Blau and five checkpoints sampled at evenly spaced intervals during training for our method. We compute each metric separately for each variant or checkpoint and report the mean for each method.

We evaluate both methods against the original GoPro blur on 2,075 matched sharp images, using five variants generated following the original ID-Blau procedure and five checkpoints sampled at evenly spaced training epochs for our method. We compute each metric separately for each variant or checkpoint and report the mean for each method.

We follow the original metric implementations, except for CMMD, which we reimplement in PyTorch based on the original implementation.
}

\section{Additional Results}

% In this section, we provide additional visual results for the proposed method.  We first present further qualitative deblurring comparisons, followed by diverse trajectory visualizations to show the temporal and geometric variations synthesized by our trajectory-aware augmentation.

\subsection{Additional Qualitative Results}
\label{app:additional_qualitative}
% Additional deblurring visual comparisons on GoPro, HIDE, and RSBlur.

We provide additional qualitative comparisons on the GoPro and
HIDE datasets.
% Figures~\ref{fig:additional_gopro_10} and~\ref{fig:additional_gopro_50} present results on the GoPro test set using 10\% and 50\% of the training data, respectively, complementing the quantitative evaluation under limited-data settings.

\begin{figure*}[t]
    \centering
    \begin{subfigure}{\textwidth}
        \centering
        \includegraphics[width=\linewidth]{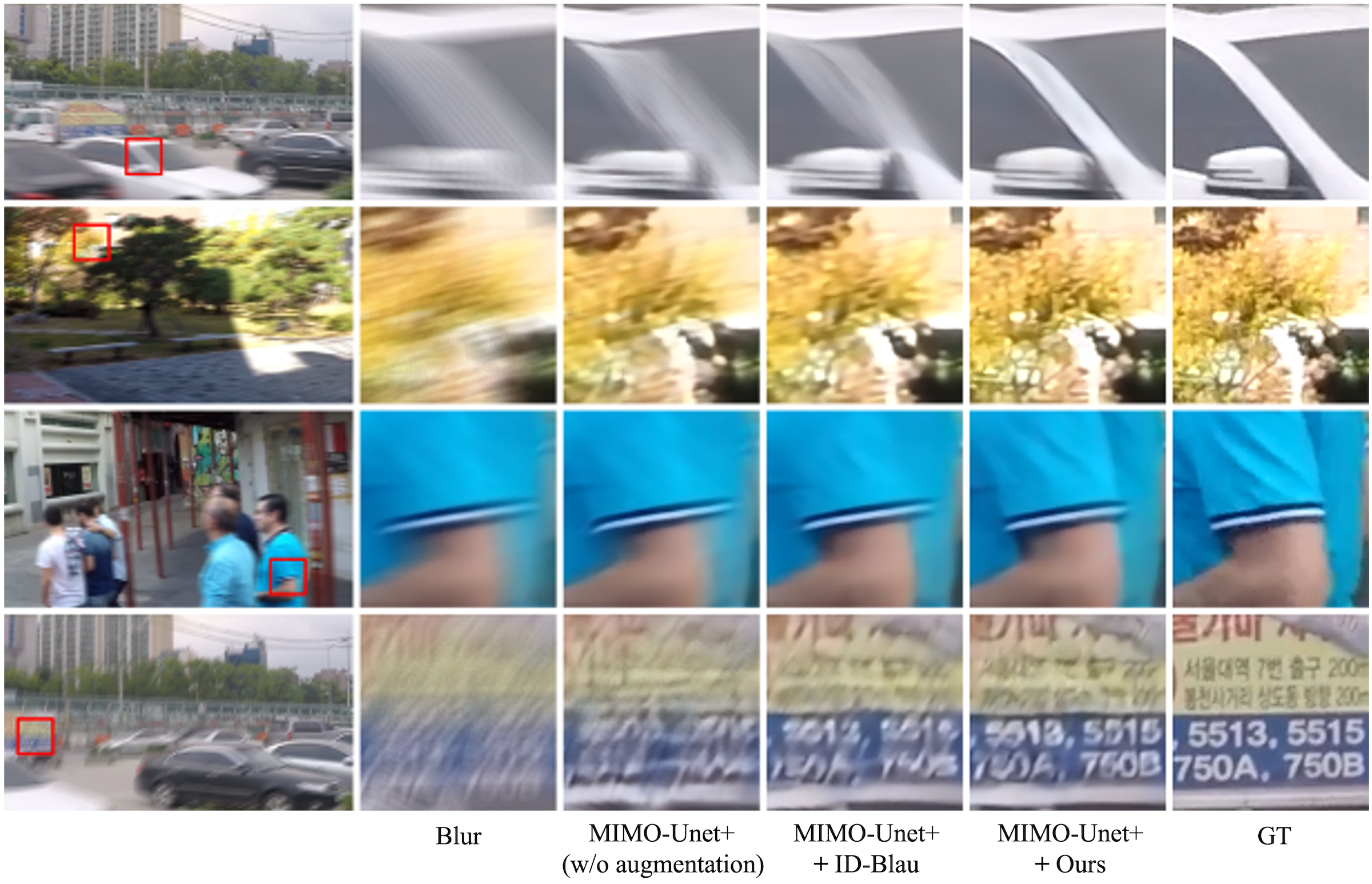}
        \caption{Additional qualitative results on the GoPro test set using 10\% of the training data.}
    \end{subfigure}
    \vspace{4mm}
    \begin{subfigure}{\textwidth}
        \centering
        \includegraphics[width=\linewidth]{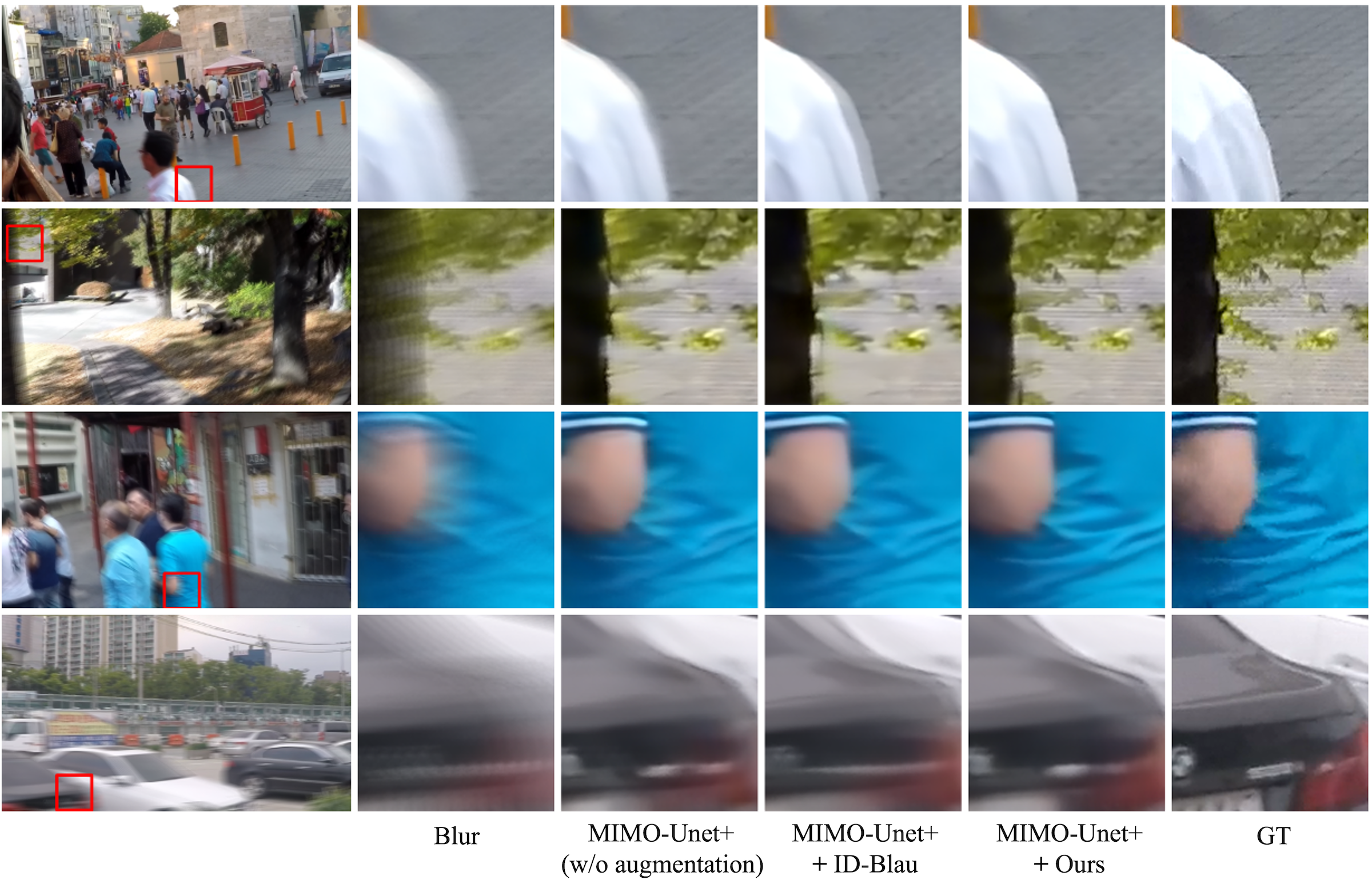}
        \caption{Additional qualitative results on the GoPro test set using 50\% of the training data.}
    \end{subfigure}
    \caption{Additional qualitative results on the GoPro dataset.}
    \label{fig:additional_gopro}
\end{figure*}

\begin{figure}[!t]
    \centering
    \includegraphics[width=0.98\linewidth]{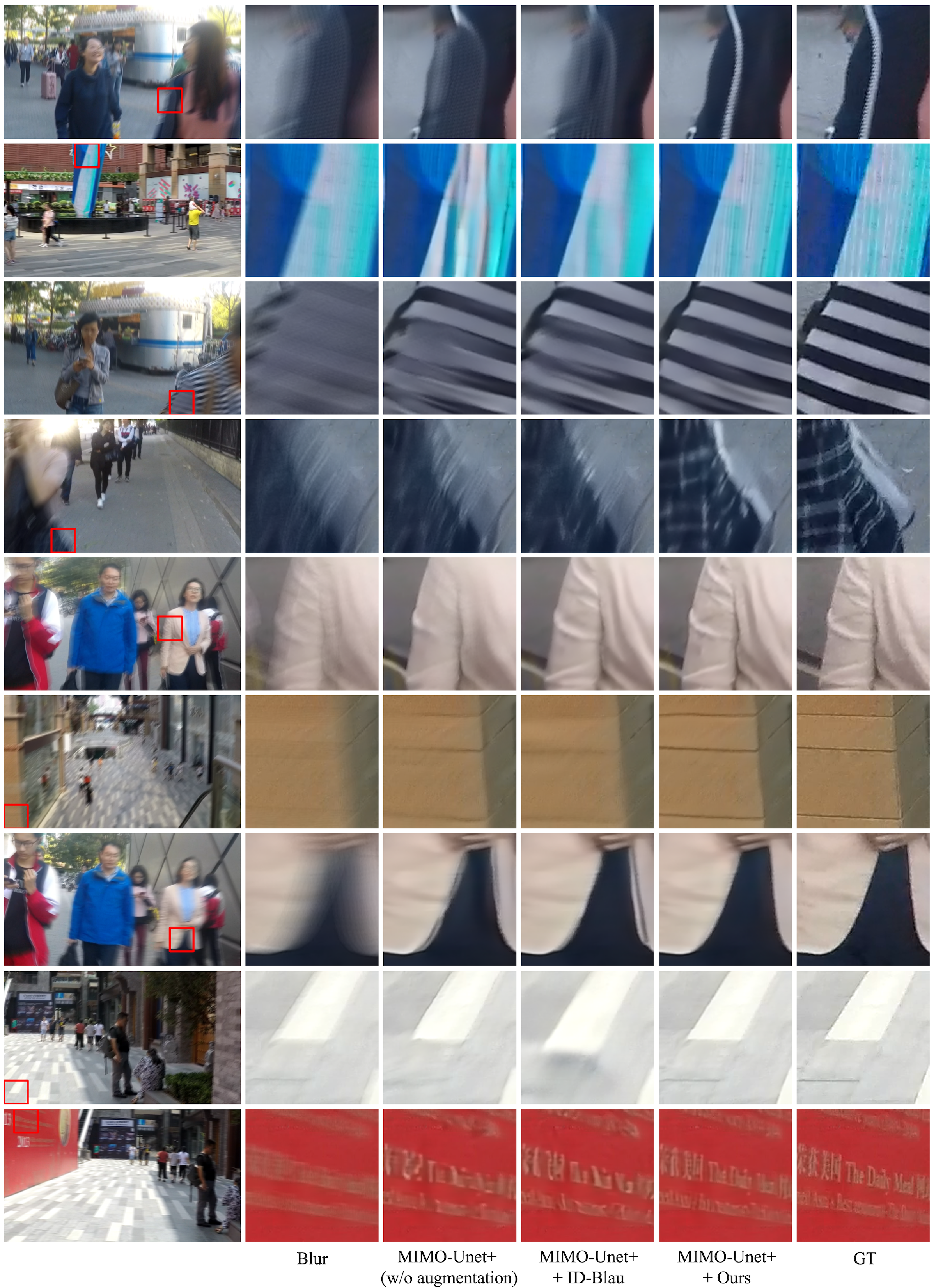}
    \caption{Qualitative results on the HIDE dataset. }
    \label{fig:additional_hide}
\end{figure}

Figure~\ref{fig:additional_gopro} presents additional results on the GoPro test set using 10\% and 50\% of the training data in panels (a) and (b), respectively, complementing the quantitative evaluation under limited-data settings.
Figure~\ref{fig:additional_hide} presents additional results on HIDE to examine generalization across datasets.
These comparisons focus on the restoration of fine structures and object boundaries, as well as residual blur and artifacts.
Our method effectively restores fine structures while suppressing residual blur and undesired artifacts.

% \begin{figure*}[!t]
%     \centering
%     \includegraphics[width=\textwidth]{figure7.png}
%     \caption{Additional qualitative results on the GoPro test set using
%     10\% of the training data.}
%     \label{fig:additional_gopro_10}
%     \vspace{-2mm}
% \end{figure*}

% \begin{figure*}[!t]
%     \centering
%     \includegraphics[width=\textwidth]{figure8.png}
%     \caption{Additional qualitative results on the GoPro test set using
%     50\% of the training data.}
%     \label{fig:additional_gopro_50}
%     \vspace{-2mm}
% \end{figure*}

\subsection{Additional Trajectory Visualization}
\begin{figure}[!t]
    \centering
    \includegraphics[width=\linewidth]{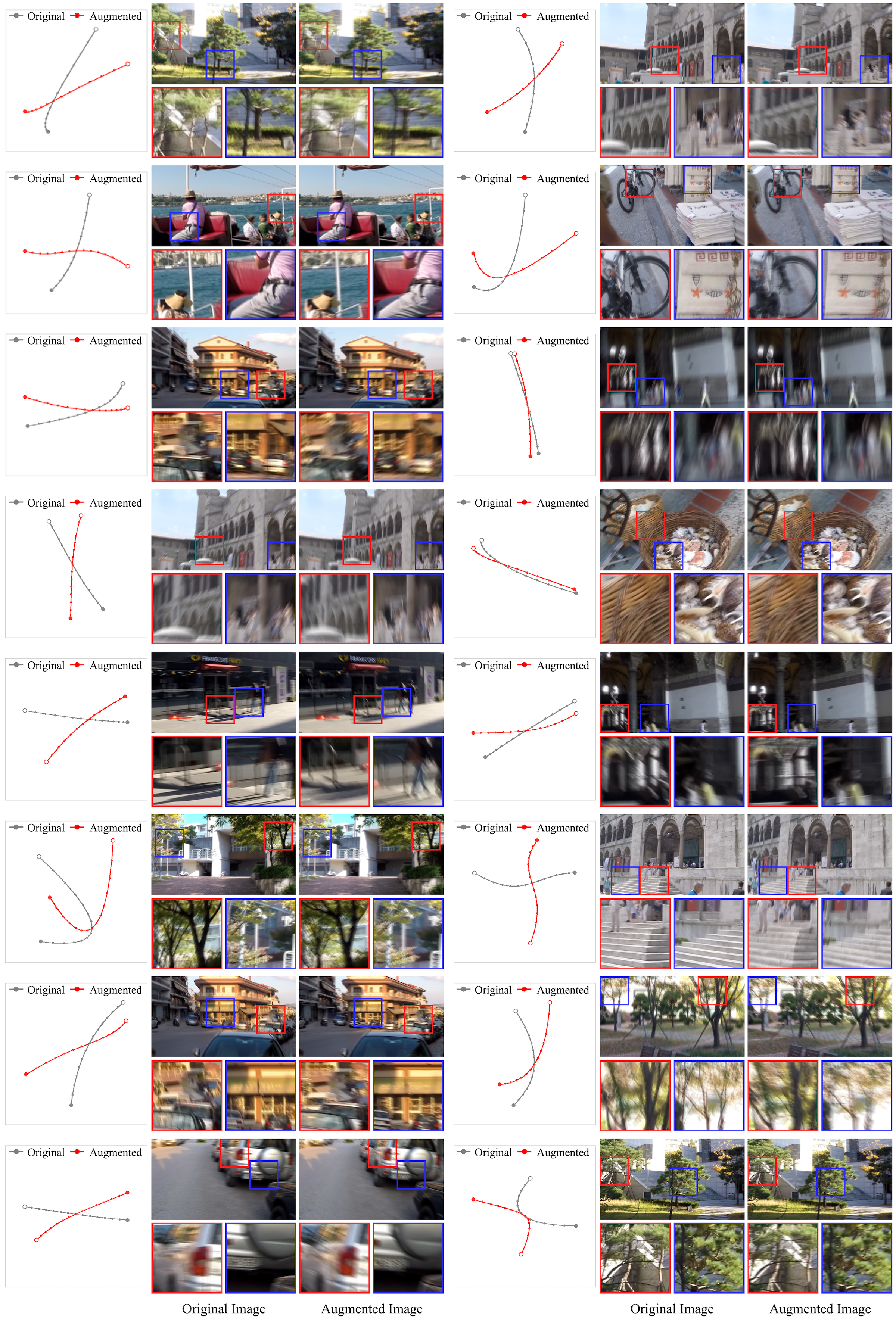}
    \caption{Additional visualizations of global motion trajectories
    and their augmented variants. }
    \label{fig:additional_trajectory}
\end{figure}

Figure~\ref{fig:additional_trajectory} presents additional
examples of estimated global motion trajectories and their augmented variants.
The comparisons illustrate how trajectory-aware augmentation modifies motion dynamics and path geometry, producing diverse motion patterns from each estimated trajectory.
The corresponding synthesized images exhibit natural-looking blur that reflects these trajectory variations while preserving the underlying scene content.

\subsection{Additional Local Trajectory Visualization}
\label{app:additional_local_trajectory}
\begin{figure}[t]
    \centering
    \includegraphics[width=\linewidth]{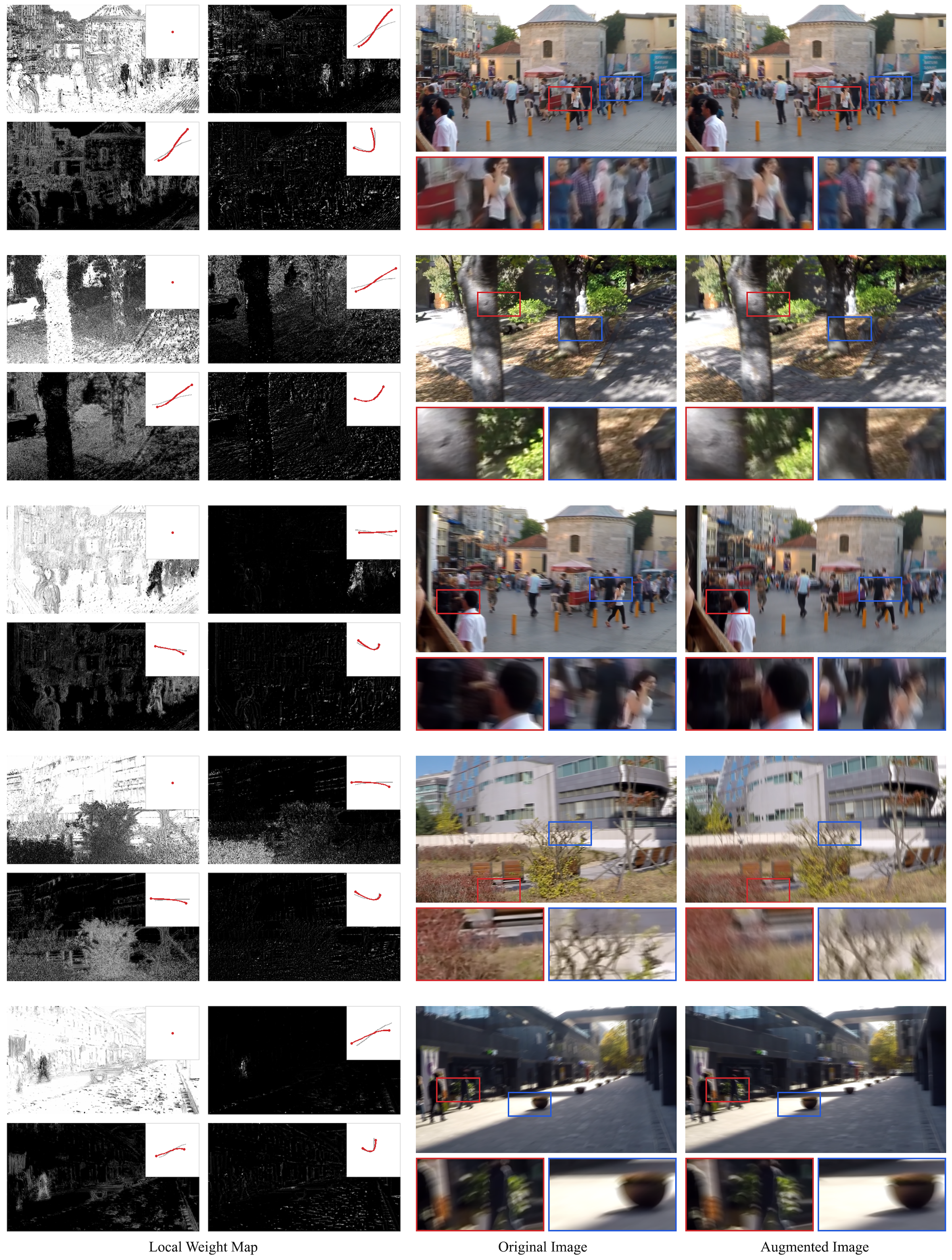}
    \caption{Additional local trajectory visualizations with spatial mixing weights (left) and synthesized blur comparisons before and after augmentation (right). }
    \label{fig:additional_local_trajectory}
\end{figure}

Figure~\ref{fig:additional_local_trajectory} provides additional examples of local trajectory augmentation and the corresponding synthesized blurred images. 
By perturbing local motion trajectories while retaining their spatial mixing weights, our method introduces diverse, spatially varying blur patterns. The resulting images exhibit natural-looking local blur while preserving the underlying scene content.

% \subsection{Additional Reblurring Reconstruction Results}
% \label{app:additional_reblurring}

% We provide additional visualizations of input blurred images, their reblurring reconstructions, and the estimated motion trajectories.
% Using the predicted global and local motion parameters, our method reconstructs the observed blur from the corresponding sharp images.
% The reconstructions closely reproduce the spatially varying blur patterns in the input images, illustrating the ability of the trajectory representation to capture diverse motion blur.

\end{document}